\documentclass[10pt,twocolumn,letterpaper]{article}
\usepackage[pagenumbers]{cvpr}
\usepackage{amsmath}
\usepackage{amssymb}
\usepackage{graphicx}
\usepackage{booktabs}
\usepackage{siunitx}
\usepackage{colortbl}
\usepackage{arydshln}
\usepackage{cuted}
\usepackage{currfile}
\usepackage{float}
\usepackage{tikz}

\colorlet{colorFst}{Green!25}
\colorlet{colorSnd}{SpringGreen!45}
\colorlet{colorTrd}{Yellow!30}
\newcommand{\fs}{\cellcolor{colorFst}\bfseries}
\newcommand{\nd}{\cellcolor{colorSnd}}
\newcommand{\rd}{\cellcolor{colorTrd}}
\newcommand{\nscene}[1]{\num[round-precision=1]{#1}}
\newcommand{\navg}[1]{\num[round-precision=2]{#1}}
\newcommand{\nthree}[1]{\num[round-precision=3]{#1}}

\newcommand{\method}{WildFlow}
\newcommand{\methodtable}{\method{} (Ours)}

\newcommand{\bp}{\mathbf{p}}

\newcommand{\bw}{\mathbf{w}}

\newcommand{\figref}[1]{Fig.~\ref{#1}}
\newcommand{\secref}[1]{Sec.~\ref{#1}}
\newcommand{\eqnref}[1]{Eq.~\eqref{#1}}
\newcommand{\tabref}[1]{Table~\ref{#1}}

\definecolor{cvprblue}{rgb}{0.21,0.49,0.74}
\usepackage[pagebackref,breaklinks,colorlinks,allcolors=cvprblue]{hyperref}

\def\confName{CVPR}
\def\confYear{2027}

\title{WildFlow: Monocular Dynamic SLAM via Online Flow Residual Learning}

\author{Namtae Kim \qquad Haebeom Jung \qquad Jaesik Park\\
Seoul National University, Republic of Korea\\
{\tt\small \{knt0613, haebeom.jung, jaesik.park\}@snu.ac.kr}
}

\begin{document}
\maketitle
\begin{strip}
\vspace{-11mm}
\centering
\includegraphics[width=\textwidth]{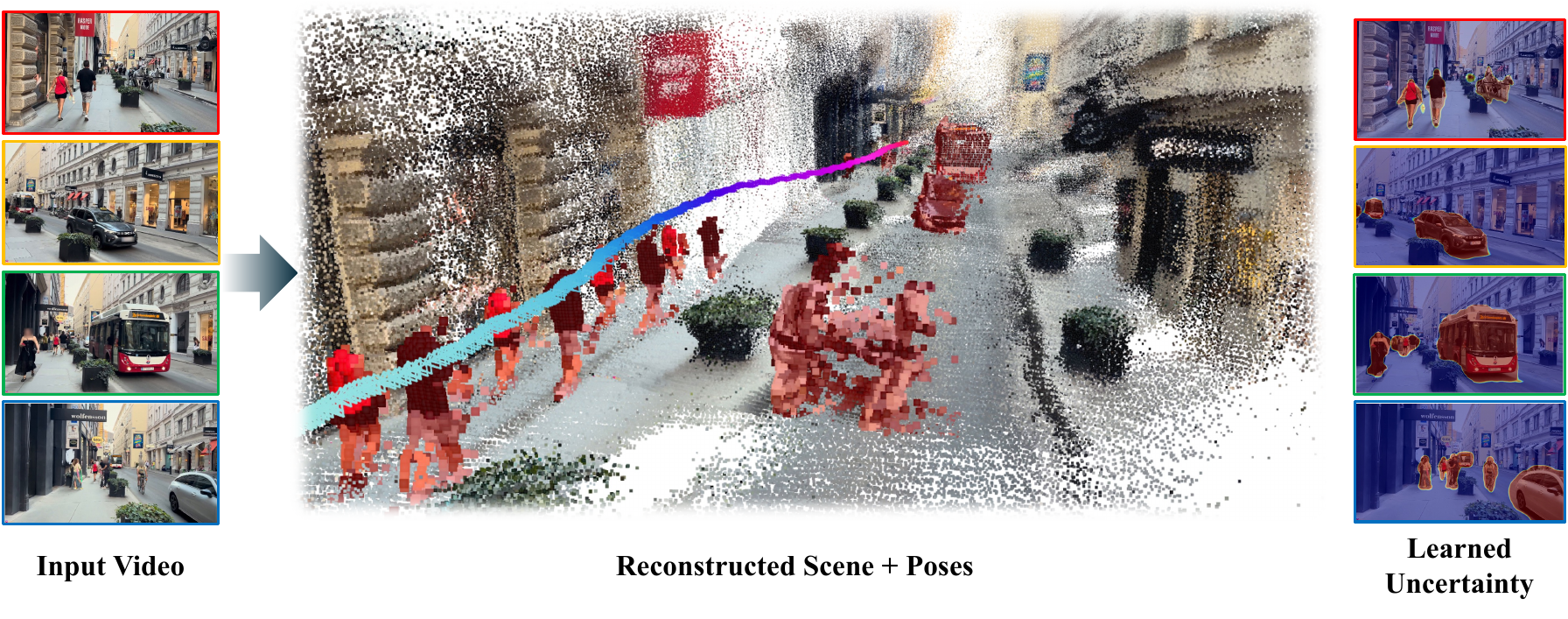}
\captionsetup{hypcap=false}
\vspace{-9mm}
\captionof{figure}{\textbf{Tracking and uncertainty in a dynamic scene.}
Given a monocular video (left), \method{} estimates a camera trajectory and scene point cloud (middle) while predicting per-pixel uncertainty for moving objects (right).}
\label{fig:teaser}
\captionsetup{hypcap=true}
\end{strip}

\begin{abstract}
Most visual SLAM systems assume a static scene, which can limit tracking and reconstruction accuracy in dynamic environments.
We present \textbf{\method{}}, a monocular dynamic SLAM pipeline that learns per-pixel uncertainty online from optical flow.
The predicted uncertainty reduces the influence of dynamic object on camera tracking.
We robustly fit rigid flow to optical flow and define the differences between them as flow residuals.
We use these noisy residuals from multiple keyframes to train a predictor conditioned on pretrained visual features, rather than to identify dynamic regions directly.
This allows motion evidence from other keyframes to inform uncertainty predictions at pixels with similar visual features.
The predicted uncertainty rescales correspondence confidence in bundle adjustment.
Our system uses monocular RGB input without predefined semantic categories.
Across Bonn, TUM, Wild-SLAM, and DROID-W, \method{} achieves the best average camera tracking accuracy among the compared methods.
Ablations show that learning uncertainty from flow residuals yields lower tracking error than using the residuals directly.
The system processes the evaluated indoor benchmarks at around 10 FPS.

\end{abstract}

\section{Introduction}
\label{sec:intro}

Visual SLAM estimates camera motion and scene structure from image sequences.
Most systems assume a static scene~\cite{engel2017dso,teed2021droidslam}, but real-world videos often contain independently moving objects.
Their motion violates this assumption and can bias camera pose and scene structure estimates, degrading camera tracking and reconstruction~\cite{zhang2020flowfusion}.

Recent methods~\cite{zheng2025fwildgsslam,Li_2026droidw} address dynamic scenes by estimating per-pixel uncertainty to limit the impact of dynamic objects on camera tracking.
WildGS-SLAM~\cite{zheng2025fwildgsslam} derives this uncertainty from rendering consistency, while DROID-W~\cite{Li_2026droidw} uses multi-view feature consistency.
However, rendering consistency depends on reconstruction quality, while multi-view feature similarity can remain high at rigidly projected correspondences even for independently moving objects.

Optical flow provides complementary motion evidence by measuring image displacement across frames~\cite{cheng2019improving,zhang2020flowfusion}.
These methods compare this displacement with the motion predicted from camera motion and scene geometry under a static-scene assumption.
However, optical flow and depth errors, together with weak object motion, can lead to noisy or incomplete motion masks.
To mitigate these issues, several systems combine flow-based masks with semantic masks of potentially movable objects~\cite{jiang2024rodynslam,ruan2023dnslam,schischka2024dynamon,Wang_2026flow4dgsslam}.
These semantic masks are limited to predefined object categories and do not by themselves establish whether an object is moving.

We present \textbf{\method{}}, a monocular SLAM pipeline that combines optical-flow motion evidence with online uncertainty learning.
It uses flow residuals to train a feature-conditioned predictor, rather than to identify dynamic regions directly.
We robustly fit rigid flow to estimated optical flow.
Their difference defines a per-pixel flow residual whose magnitude measures inconsistency with the fitted static-scene model.
These residuals supervise a predictor conditioned on pretrained visual features and shared across registered keyframes.
Learning this shared mapping across keyframes can reduce sensitivity to noise in individual residuals.
Through the shared predictor, motion evidence from other keyframes can inform uncertainty estimates at pixels with similar visual features, even when their local residuals provide weak evidence of independent motion.
The predicted uncertainty rescales correspondence confidence in dense bundle adjustment (DBA) to reduce the influence of independently moving objects on camera pose and scene geometry estimation.
The system uses monocular RGB input without predefined semantic categories.

We evaluate camera tracking on Bonn, TUM, Wild-SLAM, and the DROID-W benchmark.
Ablations examine the benefit of learning uncertainty from residuals over using them directly for correspondence weighting.

Our contributions are twofold:
\begin{itemize}
    \item We introduce a monocular dynamic SLAM system that learns per-pixel uncertainty online from flow residuals and uses it to rescale correspondence confidence in DBA.
    \item We achieve the lowest average ATE RMSE among the compared methods on Bonn, TUM, Wild-SLAM, and DROID-W, while processing the evaluated indoor benchmarks at around 10 FPS.
\end{itemize}

\section{Related Work}
\label{sec:related}

\noindent\textbf{Visual SLAM.}
Classical visual SLAM estimates camera poses and scene structure from photometric or geometric constraints~\cite{newcombe2011dtam,engel2014lsdslam,engel2017dso,izadi2011kinectfusion,whelan2016elasticfusion}.
Learned geometry and correspondence models extend this framework to more challenging images~\cite{zhou2018deeptam,bloesch2018codeslam,czarnowski2020deepfactors,Teed2020DeepV2D}.
DROID-SLAM~\cite{teed2021droidslam} predicts dense correspondences and confidence maps, then refines camera poses and disparities through DBA.
Other systems use neural implicit representations, neural point clouds, or Gaussian maps~\cite{sucar2021imap,zhu2022niceslam,sandstrom2023pointslam,keetha2024splatam,matsuki2024monogs}.
Pretrained geometry models also support dense reconstruction and tracking~\cite{wang2024dust3r,leroy2024mast3r,murai2025mast3rslam,wang2025vggt}.
\begin{figure*}[t]
\centering
\includegraphics[width=\textwidth]{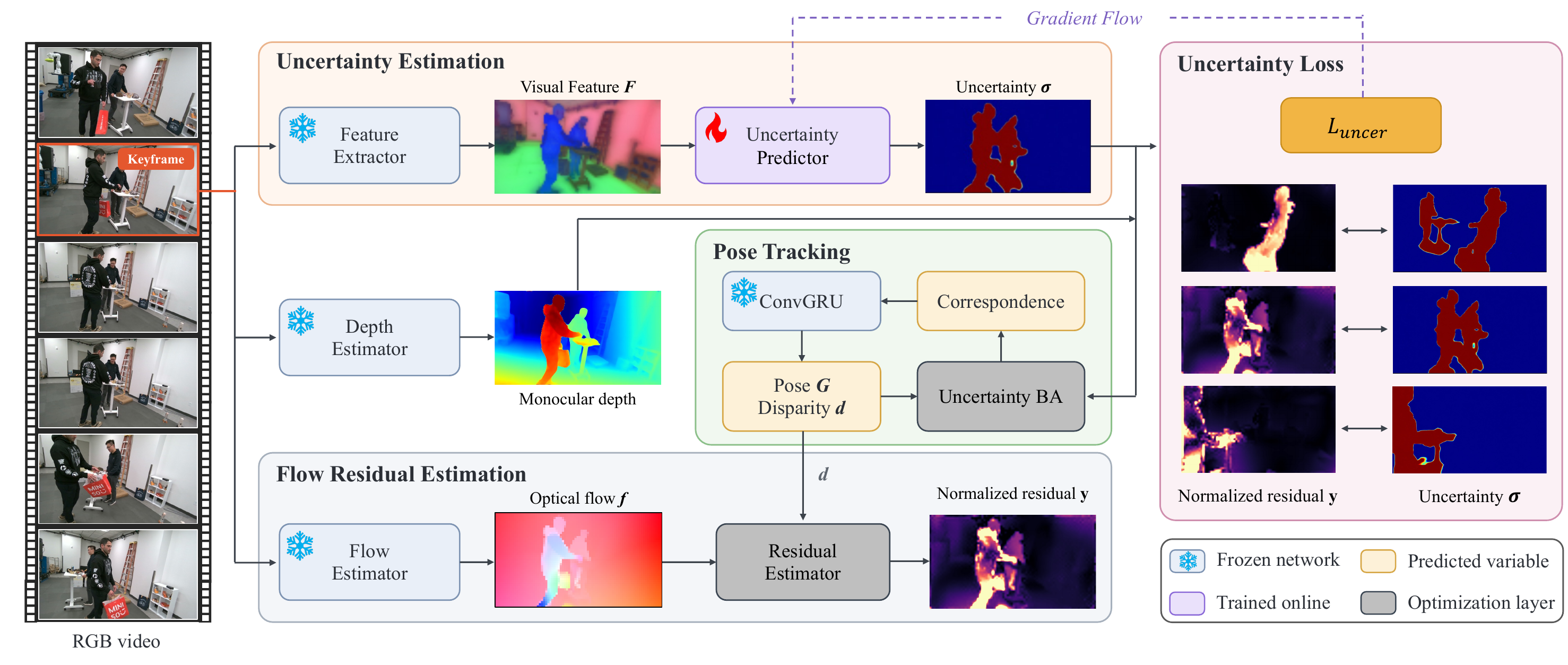}
\caption{\textbf{Overview of the proposed pipeline.}
From an RGB video, the system derives multi-frame flow residuals and uses them as online supervision for feature-conditioned uncertainty.
The predicted uncertainty rescales correspondence confidence in DBA for robust pose and geometry estimation.}
\label{fig:overview}
\vspace{-4mm}
\end{figure*}

\paragraph{Dynamic Visual SLAM.}
Methods for dynamic scenes often identify observations that violate a static scene model.
Geometric approaches use photometric or depth inconsistency to suppress dynamic content~\cite{scona2018staticfusion,palazzolo2019refusion}.
FlowFusion~\cite{zhang2020flowfusion} compares observed optical flow with the flow induced by camera motion.
DytanVO~\cite{shen2023dytanvo} jointly estimates camera motion and motion segmentation.
Flow4DGS-SLAM~\cite{Wang_2026flow4dgsslam} robustly fits the flow induced by camera motion to observed flow and thresholds their residual to obtain a motion mask.
It combines this mask with detections of people, which can remain marked when their flow residual falls below the threshold.

Methods based on semantics or object detection identify potentially dynamic objects~\cite{yu2018dsslam,bescos2018dynaslam,zhong2018detectslam,huang2025vipe}.
Other systems combine such priors with motion or geometric cues~\cite{jiang2024rodynslam,ruan2023dnslam,schischka2024dynamon,xu2024dgslam}.
These methods commonly use their dynamic evidence to select or weight observations during tracking.

Other methods model scene motion as part of reconstruction.
DynamicFusion~\cite{newcombe2015dynamicfusion} reconstructs deforming scenes, and systems that represent individual objects track them alongside the camera~\cite{runz2017cofusion,runz2018maskfusion,barsan2018dynslam}.
Tracks over many frames and learned geometry support camera estimation in unconstrained dynamic videos~\cite{zhao2022particlesfm,chen2024leapvo,zhang2022casualsam,li2025megasam,zhang2025monst3r,chen2025easi3r}.
Dynamic Gaussian systems represent scene content that changes over time~\cite{wu2025addslam,liu2025sddslam,li20254dgsslam,Wang_2026flow4dgsslam}.
Our system uses flow residuals as online supervision for a feature-conditioned uncertainty predictor, whose output rescales correspondence confidence during camera tracking.

\noindent\textbf{Visual Features for Robust Reconstruction.}
Pretrained visual features can support uncertainty predictions at pixels with similar features.
NeRF On-the-go~\cite{ren2024nerfonthego} learns uncertainty at each pixel to suppress distractors during reconstruction.
WildGaussians and SpotLessSplats use uncertainty or inlier predictions for Gaussian reconstruction~\cite{kulhanek2024wildgaussians,sabour2025spotlesssplats}.
In visual SLAM, WildGS-SLAM~\cite{zheng2025fwildgsslam} trains an uncertainty predictor using consistency between rendered images and observations, as well as a depth consistency term.
DROID-W~\cite{Li_2026droidw} supervises uncertainty with the similarity of DINO features at rigidly projected correspondences and uses the predicted uncertainty in DBA.
Both methods infer motion effects through consistency, whereas flow residuals explicitly compare observed image displacement with rigidly predicted motion.

Contemporaneous work FLoTS-SLAM~\cite{du2026flotsslam} also learns a feature-conditioned uncertainty predictor, using residuals from tracker correspondences and feature consistency for supervision.
It combines this predictor with two-stage optimization and dynamic-pixel re-anchoring.
Our method instead supervises the predictor with residuals between separately estimated optical flow and robustly fitted rigid flow, and uses the predicted uncertainty to rescale correspondence confidence in DBA.

\section{Method}
\label{sec:method}

We use flow residuals as supervision for online uncertainty learning in monocular dynamic SLAM.
We first fit rigid flow to estimated optical flow and measure the flow residuals.
These residuals supervise a shared predictor conditioned on pretrained visual features, allowing evidence from multiple observations to inform the same feature-to-uncertainty mapping.
The predicted uncertainty then rescales correspondence confidence in the DBA backend~\cite{teed2021droidslam,Li_2026droidw}.
The overall pipeline is illustrated in~Fig.~\ref{fig:overview}.

\subsection{Tracking Model and Notation}
\label{sec:opt_form}

For each active keyframe $i$, the backend maintains a camera pose $\mathbf{G}_i\in SE(3)$ and an inverse-depth, or disparity, map $\mathbf{d}_i\in\mathbb{R}^{\frac{H}{8}\times\frac{W}{8}}$.
Let $\mathcal{V}$ denote the active keyframes and $\mathcal{E}$ their temporally nearby or co-visible pairs.
For the pixel grid $\mathbf{p}_i$ in frame $i$, the correspondence predicted by the static-scene model is
\begin{equation}
    \mathbf{p}_{ij}=
    \Pi_c\left(
        \mathbf{G}_j\mathbf{G}_i^{-1}\circ\Pi_c^{-1}(\mathbf{p}_i,\mathbf{d}_i)
    \right),
    \label{eq:rigid_corres}
\end{equation}
where $\Pi_c$ and $\Pi_c^{-1}$ denote projection and back-projection.
A recurrent update operator predicts a target correspondence $\mathbf{p}_{ij}^{*}$ and confidence map $\mathbf{w}_{ij}$~\cite{teed2021droidslam}.
The baseline objective jointly refines poses and disparities:
\begin{equation}
    \mathbf{E}(\mathbf{G},\mathbf{d})=
    \sum_{(i,j)\in\mathcal{E}}
    \left\|\mathbf{p}_{ij}^{*}-\mathbf{p}_{ij}\right\|_{\boldsymbol{\Sigma}_{ij}}^{2},
    \qquad
    \boldsymbol{\Sigma}_{ij}=\mathrm{diag}(\mathbf{w}_{ij}).
    \label{eq:droid_ba}
\end{equation}
Here, $\|\mathbf{e}\|_{\boldsymbol{\Sigma}}^2=\mathbf{e}^{\top}\boldsymbol{\Sigma}\mathbf{e}$.
A correspondence on a moving object can correctly associate the same physical point across frames while violating the static-scene model in~Eq.~\eqref{eq:rigid_corres}.
Optimizing these correspondences under the static-scene model can introduce errors in the estimated camera poses and scene geometry.
We therefore learn per-pixel uncertainty to control their contribution to~Eq.~\eqref{eq:droid_ba}, while retaining the existing DBA solver.

\subsection{Flow Residuals as Online Supervision}
\label{sec:flow_cues}

Using the current keyframe disparity, we robustly fit rigid flow to estimated optical flow and compute the flow residuals between them. 
Their magnitudes indicate inconsistency with the fitted static-scene model and provide motion evidence for uncertainty learning.

\noindent\textbf{Robust rigid-flow fitting.}
For each keyframe $i$ and nearby video frame $j$, an optical flow model~\cite{bargatin2025memfof} predicts $\mathbf{f}_{ij}(\mathbf{p})$.
Using the current disparity $\mathbf{d}_i$ and camera intrinsics, we approximate rigid flow by $\mathbf{J}(\mathbf{p},\mathbf{d}_i(\mathbf{p}))\boldsymbol{\xi}$, where $\boldsymbol{\xi}\in\mathbb{R}^{6}$ is a small camera-motion twist and $\mathbf{J}\in\mathbb{R}^{2\times6}$ is the image Jacobian.
We fit a dominant camera motion for each image pair using a Cauchy penalty on the horizontal and vertical flow residuals:
\begin{equation}
    \hat{\boldsymbol{\xi}}_{ij}=
    \arg\min_{\boldsymbol{\xi}}
    \sum_{\mathbf{p}}\sum_{c\in\{u,v\}}
    \rho\!\left(
        f_{ij,c}(\mathbf{p})
        -[\mathbf{J}(\mathbf{p},\mathbf{d}_i(\mathbf{p}))\boldsymbol{\xi}]_c
    \right),
    \label{eq:rigid_flow_fit}
\end{equation}
Here, $\rho$ denotes the Cauchy penalty, and $c\in\{u,v\}$ indexes the horizontal and vertical flow components.
We solve the fitting problem using Iteratively Reweighted Least Squares (IRLS).
The robust penalty limits the contribution of large residuals to the camera-motion fit.
The fitted rigid flow is
\begin{equation}
    \hat{\mathbf{f}}_{ij}(\mathbf{p})=
    \mathbf{J}(\mathbf{p},\mathbf{d}_i(\mathbf{p}))\hat{\boldsymbol{\xi}}_{ij}.
    \label{eq:fitted_flow}
\end{equation}

\noindent\textbf{Residual computation and normalization.}
For each image pair, the pairwise flow residual is
\begin{equation}
    \Delta\mathbf{f}_{ij}(\mathbf{p})=
    \mathbf{f}_{ij}(\mathbf{p})-\hat{\mathbf{f}}_{ij}(\mathbf{p}),
    \label{eq:flow_residual}
\end{equation}
The pairwise flow residuals for keyframe $i$ are defined on its pixel grid.
We divide each pairwise flow residual $\Delta\mathbf{f}_{ij}$ by its signed temporal offset and average the resulting vectors to obtain $\Delta\mathbf{f}_i$.
Further details are provided in \secref{sec:supp_implementation} of the supplementary material.
The flow residual magnitude at each pixel is
\begin{equation}
    r_i(\mathbf{p})=
    \left\|\Delta\mathbf{f}_i(\mathbf{p})\right\|_2.
    \label{eq:flow_residual_magnitude}
\end{equation}
These magnitudes provide evidence of independent object motion, but this evidence is confounded by flow and depth errors, occlusions, and inaccuracies in the rigid-motion approximation.
We therefore \emph{use flow residual magnitudes as supervision rather than directly mapping them to correspondence weights.}
To account for differences in residual magnitude across keyframes, we compute the median $q_{50}$ and 90th percentile $q_{90}$ over the pixel-wise residual magnitudes within each keyframe.
We then define the normalized residual $y_i(\mathbf{p})$ at each pixel:
\begin{equation}
    \begin{aligned}
        a_i&=\operatorname{clip}(q_{90}-q_{50},0.2,1.0),\\
        y_i(\mathbf{p})&=\max\left(0,\frac{r_i(\mathbf{p})-q_{50}}{a_i}\right).
    \end{aligned}
    \label{eq:quantile_residual}
\end{equation}
The normalized residual is zero for pixels whose residual magnitude is at or below the keyframe median and increases with residual magnitude above the median.
It measures relative disagreement with the fitted rigid flow rather than an absolute probability of independent motion.

\subsection{Learning Uncertainty Across Observations}
\label{sec:uncer_est}

Rather than directly identifying dynamic regions from flow residuals, we use normalized residuals to train a shared mapping from pretrained visual features to uncertainty.
Observations from multiple keyframes update the same predictor, allowing their motion evidence to influence predictions at pixels with related features.

\begin{table*}[t]
\centering
\footnotesize
\setlength{\tabcolsep}{3.0mm}
\resizebox{\textwidth}{!}{%
\begin{tabular}{lrrrrrrrrr}
\toprule
Method & \texttt{Balloon} & \texttt{Balloon2} & \texttt{Crowd} & \texttt{Crowd2} & \texttt{Person} & \texttt{Person2} & \texttt{Moving} & \texttt{Moving2} & \textbf{Avg.}\\
\midrule
MonST3R~\cite{zhang2025monst3r} & 7.2 & 6.0 & 6.6 & 6.9 & 9.8 & 16.1 & 3.5 & 6.7 & 7.85\\
DROID-SLAM~\cite{teed2021droidslam} & 7.5 & 4.1 & 5.2 & 6.5 & 4.3 & 5.4 & 2.3 & 4.0 & 4.91\\
MegaSaM~\cite{li2025megasam} & 3.7 & \rd 2.6 & \rd 1.6 & 7.2 & 4.1 & 4.0 & \nd 1.4 & 3.4 & 3.51\\
ViPE~\cite{huang2025vipe} & \rd 3.3 & 2.7 & 2.6 & 3.9 & \rd 3.4 & 3.8 & \nd 1.4 & \fs 2.3 & 2.93\\
WildGS-SLAM~\cite{zheng2025fwildgsslam} & \nd 2.8 & \fs 2.4 & \rd 1.6 & \rd 2.2 & 3.9 & 3.1 & 1.7 & \nd 2.5 & 2.52\\
WildPose~\cite{zheng2026WildPose} & \fs 2.6 & \fs 2.4 & \nd 1.4 & \nd 1.9 & 4.0 & \fs 2.6 & \fs 1.3 & \rd 2.7 & \rd 2.36\\
DROID-W~\cite{Li_2026droidw} & \fs 2.6 & \nd 2.5 & \fs 1.3 & \fs 1.8 & \nd 3.3 & \rd 2.9 & \rd 1.6 & \fs 2.3 & \nd 2.30\\
\textbf{\methodtable{}} & \fs \nscene{2.569} & \nd \nscene{2.478} & \nd \nscene{1.412} & \fs \nscene{1.830} & \fs \nscene{2.859} & \nd \nscene{2.806} & \nd \nscene{1.398} & \fs \nscene{2.258} & \fs \navg{2.20125}\\
\bottomrule
\end{tabular}%
}
\caption{\textbf{Tracking performance on the Bonn RGB-D Dynamic Dataset~\cite{palazzolo2019refusion}} (ATE RMSE $\downarrow$ [cm]).
Best results are highlighted as \colorbox{colorFst}{\textbf{first}}, \colorbox{colorSnd}{second}, and \colorbox{colorTrd}{third}.}
\label{tab:bonn_tracking}
\end{table*}

\begin{table}[t]
\centering
\scriptsize
\setlength{\tabcolsep}{1.5mm}
\resizebox{\columnwidth}{!}{%
\begin{tabular}{lrrrrr}
\toprule
Method & \texttt{f3/ws} & \texttt{f3/wx} & \texttt{f3/wr} & \texttt{f3/whs} & \textbf{Avg.}\\
\midrule
MonST3R~\cite{zhang2025monst3r} & 2.2 & 27.3 & 13.6 & 19.8 & 15.73\\
DROID-SLAM~\cite{teed2021droidslam} & 1.2 & 1.6 & 4.0 & 2.2 & 2.25\\
MegaSaM~\cite{li2025megasam} & \rd 0.6 & \rd 1.5 & \nd 2.6 & 1.8 & 1.63\\
WildGS-SLAM~\cite{zheng2025fwildgsslam} & \fs 0.4 & \nd 1.3 & 3.3 & \nd 1.6 & 1.63\\
DROID-W~\cite{Li_2026droidw} & \nd 0.5 & \fs 1.2 & 3.1 & \nd 1.6 & 1.63\\
ViPE~\cite{huang2025vipe} & \nd 0.5 & \nd 1.3 & 3.0 & \nd 1.6 & \rd 1.58\\
WildPose~\cite{zheng2026WildPose} & \rd 0.6 & \nd 1.3 & \rd 2.7 & \rd 1.7 & \nd 1.57\\
\textbf{\methodtable{}} & \nd \nscene{0.455} & \fs \nscene{1.216} & \fs \nscene{2.557} & \fs \nscene{1.555} & \fs \navg{1.44575}\\
\bottomrule
\end{tabular}%
}
\caption{\textbf{Tracking performance on the TUM RGB-D dynamic sequences~\cite{sturm2012tum}} (ATE RMSE $\downarrow$ [cm]).
Averages are computed over the four listed dynamic sequences.
Best results are highlighted as \colorbox{colorFst}{\textbf{first}}, \colorbox{colorSnd}{second}, and \colorbox{colorTrd}{third}.}
\label{tab:tum_tracking}
\end{table}

\noindent\textbf{Feature-conditioned prediction.}
For each keyframe, we extract a feature map $\mathbf{F}_i$ using FiT3D~\cite{yue2024fit3d}, a refined DINOv2 representation~\cite{oquab2024dinov2}.
We use an affine predictor with a shifted Softplus activation to ensure a positive lower bound on uncertainty:
\begin{equation}
    \sigma_i(\mathbf{p})=
    \operatorname{Softplus}\!\left(
        \boldsymbol{\theta}^{\top}{\mathbf{F}}_i(\mathbf{p})
    \right),
    \label{eq:affine_uncertainty}
\end{equation}
The feature extractor remains fixed, and only $\boldsymbol{\theta}$ is updated online.
Visual features condition the predictor, while normalized residuals provide its supervision.

\noindent\textbf{Online uncertainty objective.}
Let $\mathcal{B}$ be a batch of pixel observations sampled from registered keyframes, including cached keyframes outside the active tracking window.
Using the normalized residuals from~Eq.~\eqref{eq:quantile_residual}, we define
\begin{equation}
    \mathcal{L}_{\mathrm{data}}=
    \frac{1}{|\mathcal{B}|}
    \sum_{(i,\mathbf{p})\in\mathcal{B}}
    \frac{y_i(\mathbf{p})}{\sigma_i(\mathbf{p})}.
    \label{eq:uncer_res}
\end{equation}
$\mathcal{L}_{\mathrm{data}}$ encourages larger uncertainty for larger normalized residuals.
A logarithmic prior counteracts unrestricted uncertainty growth:
\begin{equation}
    \mathcal{L}_{\mathrm{prior}}=
    \frac{1}{|\mathcal{B}|}
    \sum_{(i,\mathbf{p})\in\mathcal{B}}
    \log(1+\sigma_i(\mathbf{p})).
    \label{eq:uncer_prior}
\end{equation}
The combined objective is
\begin{equation}
    \mathcal{L}_{\mathrm{uncer}}=
    \gamma_{\mathrm{data}}\mathcal{L}_{\mathrm{data}}
    +\gamma_{\mathrm{prior}}\mathcal{L}_{\mathrm{prior}}.
    \label{eq:uncer_loss}
\end{equation}
All observations in $\mathcal{B}$ update the same predictor parameters through~Eq.~\eqref{eq:affine_uncertainty}.
Consequently, the predicted uncertainty depends on the pixel's visual feature and the mapping learned from accumulated observations, rather than on a fixed transformation of its residual alone.
We use $\sigma_i$ as a positive uncertainty scale for weighting observations under the static-scene model.
Batch construction is detailed in Supplementary \secref{sec:supp_implementation}.

\subsection{Uncertainty-Weighted DBA}
\label{sec:ugba}

The predicted uncertainty rescales the recurrent correspondence confidence during DBA:
\begin{equation}
    \boldsymbol{\Sigma}_{ij}^{\mathrm{uncer}}=
    \mathrm{diag}\left(\frac{\mathbf{w}_{ij}}{\sigma_i}\right),
    \label{eq:uncer_sigma}
\end{equation}
where division is element-wise and the reference-frame uncertainty is broadcast over the correspondence coordinates.
The confidence $\mathbf{w}_{ij}$ weights the predicted correspondence, while $\sigma_i$ adjusts its contribution using the learned motion supervision.
As a result, higher uncertainty reduces the correspondence’s contribution to pose and disparity optimization.

Object motion and the downweighting of affected observations make depth estimation in dynamic regions poorly constrained.
Following prior work~\cite{Li_2026droidw, zheng2025fwildgsslam}, we therefore apply monocular depth regularization during initialization and local DBA.
We convert metric-depth predictions~\cite{hu2024metric3d} into disparity priors $\tilde{d}_i$ and minimize
\begin{equation}
    \begin{aligned}
        \hat{\mathbf{E}}(\mathbf{G},\mathbf{d})={}&
        \sum_{(i,j)\in\mathcal{E}}
        \left\|
            \mathbf{p}_{ij}^{*}-\mathbf{p}_{ij}
        \right\|_{\boldsymbol{\Sigma}_{ij}^{\mathrm{uncer}}}^{2}\\
        &+\gamma_d\sum_{i\in\mathcal{V}}\sum_{\mathbf{p}}
        \left\|\mathbf{d}_i(\mathbf{p})-\tilde{\mathbf{d}}_i(\mathbf{p})\right\|^2,
    \end{aligned}
    \label{eq:uba_depth}
\end{equation}
The second term penalizes deviations from the disparity prior, with \(\gamma_d\) controlling the regularization strength.
The geometry update treats the predicted uncertainty as fixed and uses the existing Gauss--Newton DBA solver.

\subsection{Online Adaptation and Inference}
\label{sec:infer_details}

The uncertainty predictor is adapted online within each sequence, without additional offline training on dynamic-object labels.
After initialization, each new keyframe triggers a predictor update using flow-residual supervision sampled from registered keyframes.
We then recompute uncertainty maps and refine camera poses and disparities through local uncertainty-weighted DBA.
Residual supervision depends on the disparity estimates used in rigid-flow fitting, coupling uncertainty adaptation with geometry estimation.
After frontend tracking, final global DBA refines all keyframe poses and disparities with the predictor parameters fixed and metric-depth regularization disabled.
Detailed implementation settings are provided in Supplementary \secref{sec:supp_implementation}.

\section{Experiments}
\label{sec:experiments}
\begin{figure*}[t]
\centering
\includegraphics[width=\textwidth]{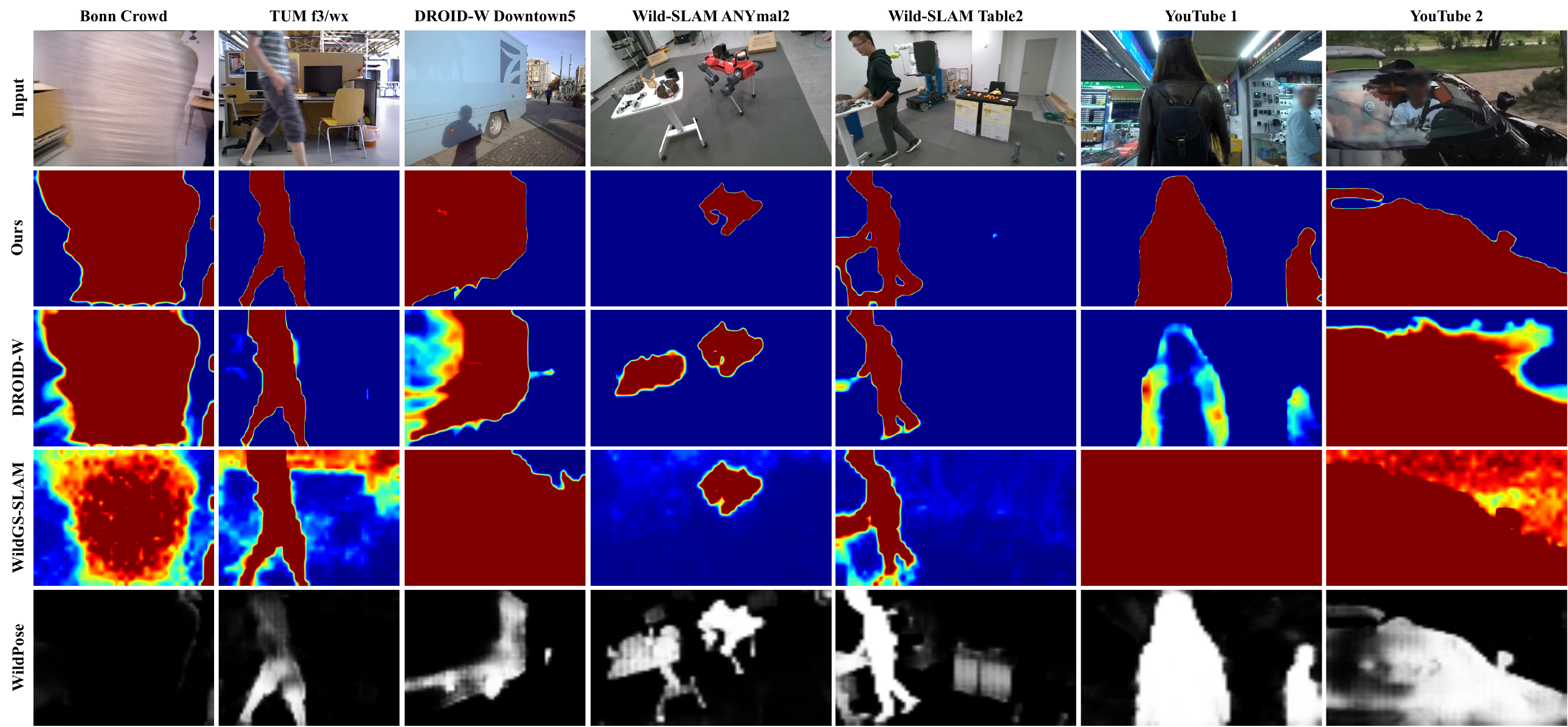}
\caption{\textbf{Qualitative comparison of uncertainty maps and motion masks.}
We compare the uncertainty maps of \method{}, DROID-W, and WildGS-SLAM with the motion masks of WildPose on Bonn, TUM, Wild-SLAM MoCap, DROID-W, and YouTube sequences.
Red and blue indicate high and low uncertainty, respectively.
Brighter regions indicate higher motion-mask responses for WildPose.}
\label{fig:mask_comparison}
\end{figure*}

\begin{figure}[t]
\centering
\includegraphics[width=\columnwidth]{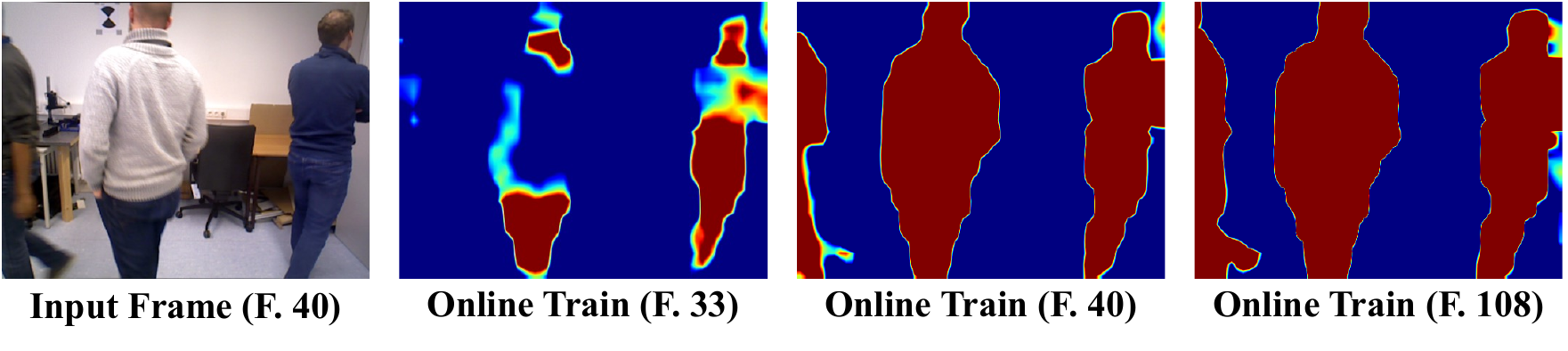}
\caption{\textbf{Online uncertainty adaptation.}
For a fixed input at frame 40, we show predictions from the shared predictor updated through frames 33, 40, and 108.
The predictor updated only through frame 33 already assigns high uncertainty to parts of the people in the later input frame.
The updates through frames 40 and 108 assign high uncertainty across all three people.
}
\label{fig:x_uncertainty_evol}
\end{figure}

We evaluate camera tracking on four public dynamic SLAM benchmarks spanning indoor and outdoor scenes.
We further examine uncertainty estimation and reconstruction qualitatively on unposed YouTube videos.

\subsection{Experimental Setup}

\paragraph{Datasets.}
We use the Bonn RGB-D Dynamic dataset~\cite{palazzolo2019refusion}, the four high-dynamic sequences of TUM RGB-D~\cite{sturm2012tum}, and the Wild-SLAM MoCap dataset~\cite{zheng2025fwildgsslam}.
These benchmarks provide reference trajectories under indoor motion from people and manipulated objects.
The Wild-SLAM MoCap sequences further include varied distractors such as robots, sports equipment, occlusions, and manipulated objects.

To assess tracking under less-controlled conditions, we additionally evaluate on the outdoor DROID-W benchmark~\cite{Li_2026droidw}.
Its sequences include longer camera trajectories with pedestrians, traffic, changing illumination, and partial over-exposure.

\noindent\textbf{Baselines.}
We use DROID-SLAM~\cite{teed2021droidslam} as the underlying SLAM baseline and compare against methods in four categories: (a) uncertainty-aware SLAM: WildGS-SLAM~\cite{zheng2025fwildgsslam} and DROID-W~\cite{Li_2026droidw}, (b) learned motion prediction: MegaSaM~\cite{li2025megasam} and WildPose~\cite{zheng2026WildPose}, (c) semantic masking: ViPE~\cite{huang2025vipe} and (d) dynamic reconstruction: MonST3R~\cite{zhang2025monst3r}.
WildGS-SLAM and DROID-W use the same monocular depth estimator~\cite{hu2024metric3d} as \method{} to obtain depth priors for tracking.
For ViPE, movable-object semantic classes are specified before evaluation.

\noindent\textbf{Evaluation protocol.}
We evaluate full-trajectory camera tracking accuracy using the standard monocular-SLAM protocol~\cite{teed2021droidslam}.
Each estimated trajectory is aligned to its reference using Sim(3) Umeyama alignment~\cite{umeyama1991least} in \texttt{evo}~\cite{grupp2017evo}, and performance is measured by the Root Mean Square Error (RMSE) of Absolute Trajectory Error (ATE).
For \method{}, following DROID-SLAM~\cite{teed2021droidslam}, we initialize each non-keyframe pose by interpolating its two neighboring keyframe poses and refine it with motion-only DBA before full-trajectory evaluation.

\noindent\textbf{Implementation Details.}
The SLAM system is initialized after accumulating 12 keyframes with sufficient motion.
We estimate optical flow with MEMFOF~\cite{bargatin2025memfof} and fit rigid flow with up to 30 Cauchy IRLS iterations.
In Eq.~\eqref{eq:affine_uncertainty}, $\operatorname{Softplus}(z)$ denotes $\log(1.1+\exp(z))$.
The affine uncertainty predictor is optimized by gradient descent with a learning rate of $0.1$ and weight decay of $0.002$.
Each new keyframe triggers up to 30 online gradient steps using batches of at most 16 registered keyframe samples.
The loss weights are $\gamma_{\mathrm{data}}=0.1$, $\gamma_{\mathrm{prior}}=0.05$, and $\gamma_d=0.01$.

\subsection{Tracking Results and Qualitative Analysis}

\noindent\textbf{Controlled indoor dynamics: Bonn and TUM.}
On Bonn, \method{} achieves the lowest average ATE at 2.20\,cm, compared with 2.30\,cm for DROID-W and 2.36\,cm for WildPose (\tabref{tab:bonn_tracking}).
In the \texttt{Crowd} example of \figref{fig:mask_comparison}, \method{} assigns high uncertainty to the blurred moving foreground person, while the WildPose mask leaves much of the person unmarked.
On the four TUM sequences, \method{} obtains the lowest average ATE at 1.45\,cm, with the clearest improvement over WildPose and DROID-W on \texttt{f3/wr} (\tabref{tab:tum_tracking}).

\begin{table*}[t]
\centering
\scriptsize
\setlength{\tabcolsep}{1.5mm}
\resizebox{\textwidth}{!}{%
\begin{tabular}{lrrrrrrrrrrr}
\toprule
Method & \texttt{ANYmal1} & \texttt{ANYmal2} & \texttt{Basketball} & \texttt{Crowd} & \texttt{Person} & \texttt{Racket} & \texttt{Stones} & \texttt{Table1} & \texttt{Table2} & \texttt{Umbrella} & \textbf{Avg.} \\
\midrule
DROID-SLAM~\cite{teed2021droidslam} & \nscene{0.600} & \nscene{4.700} & \nscene{1.200} & \nscene{2.300} & \nd \nscene{0.600} & \nscene{1.500} & \nscene{3.400} & \nscene{48.000} & \nscene{95.600} & \nscene{3.800} & \navg{16.170} \\
MonST3R~\cite{zhang2025monst3r} & \nscene{3.500} & \nscene{21.600} & \nscene{11.200} & \nscene{14.400} & \nscene{7.200} & \nscene{13.200} & \nscene{11.200} & \nscene{4.800} & \nscene{33.700} & \nscene{5.500} & \navg{12.120} \\
ViPE~\cite{huang2025vipe} & \rd \nscene{0.400} & \nd \nscene{0.700} & \nd \nscene{0.400} & \rd \nscene{0.600} & \nscene{4.800} & \rd \nscene{1.200} & \rd \nscene{0.700} & \nscene{1.700} & \nscene{14.800} & \nd \nscene{0.500} & \navg{2.590} \\
MegaSaM~\cite{li2025megasam} & \nscene{0.600} & \rd \nscene{2.700} & \rd \nscene{0.600} & \nscene{1.000} & \nscene{3.200} & \nscene{1.600} & \nscene{3.200} & \rd \nscene{1.000} & \nscene{9.400} & \rd \nscene{0.600} & \navg{2.400} \\
DROID-W~\cite{Li_2026droidw} & \nd \nscene{0.260} & \fs \nscene{0.263} & \fs \nscene{0.189} & \fs \nscene{0.286} & \rd \nscene{0.726} & \fs \nscene{0.438} & \nd \nscene{0.359} & \nd \nscene{0.649} & \nscene{2.670} & \fs \nscene{0.226} & \navg{0.6066} \\
WildGS-SLAM~\cite{zheng2025fwildgsslam} & \fs \nscene{0.200} & \fs \nscene{0.300} & \fs \nscene{0.200} & \fs \nscene{0.300} & \nscene{0.800} & \fs \nscene{0.400} & \fs \nscene{0.300} & \nd \nscene{0.600} & \rd \nscene{1.300} & \fs \nscene{0.200} & \rd \navg{0.460} \\
WildPose~\cite{zheng2026WildPose} & \fs \nscene{0.200} & \fs \nscene{0.300} & \fs \nscene{0.200} & \nd \nscene{0.400} & \fs \nscene{0.400} & \nd \nscene{0.500} & \fs \nscene{0.300} & \fs \nscene{0.500} & \nd \nscene{1.000} & \fs \nscene{0.200} & \nd \navg{0.390} \\
\textbf{\methodtable{}} & \fs \nscene{0.219} & \fs \nscene{0.208} & \fs \nscene{0.175} & \fs \nscene{0.290} & \nd \nscene{0.728} & \fs \nscene{0.402} & \fs \nscene{0.331} & \fs \nscene{0.439} & \fs \nscene{0.541} & \fs \nscene{0.234} & \fs \navg{0.3567} \\
\bottomrule
\end{tabular}%
}
\caption{\textbf{Tracking performance on the Wild-SLAM MoCap dataset~\cite{zheng2025fwildgsslam}} (ATE RMSE $\downarrow$ [cm]).
Best results are highlighted as \colorbox{colorFst}{\textbf{first}}, \colorbox{colorSnd}{second}, and \colorbox{colorTrd}{third}.}
\label{tab:mocap_tracking}
\end{table*}

\begin{table*}[t]
\centering
\footnotesize
\setlength{\tabcolsep}{5.0pt}
\resizebox{\textwidth}{!}{%
\begin{tabular}{lrrrrrrrr}
\toprule
Method & \texttt{Downtown 1} & \texttt{Downtown 2} & \texttt{Downtown 3} & \texttt{Downtown 4} & \texttt{Downtown 5} & \texttt{Downtown 6} & \texttt{Downtown 7} & \textbf{Avg.}\\
\midrule
WildPose~\cite{zheng2026WildPose} & \rd \num[round-precision=2]{0.1633} & \num[round-precision=2]{1.1202} & \rd \num[round-precision=2]{0.2869} & \fs \num[round-precision=2]{0.1988} & \fs \num[round-precision=2]{0.1702} & \num[round-precision=2]{2.4255} & \num[round-precision=2]{3.8472} & \nthree{1.1732} \\
WildGS-SLAM~\cite{zheng2025fwildgsslam} & \fs \num[round-precision=2]{0.10} & \rd \num[round-precision=2]{0.95} & \num[round-precision=2]{0.43} & \rd \num[round-precision=2]{0.36} & \num[round-precision=2]{0.87} & \rd \num[round-precision=2]{1.22} & \rd \num[round-precision=2]{0.53} & \rd \nthree{0.637} \\
DROID-W~\cite{Li_2026droidw} & \nd \num[round-precision=2]{0.15} & \nd \num[round-precision=2]{0.25} & \fs \num[round-precision=2]{0.15} & \nd \num[round-precision=2]{0.32} & \rd \num[round-precision=2]{0.24} & \nd \num[round-precision=2]{0.43} & \nd \num[round-precision=2]{0.07} & \nd \nthree{0.230} \\
\textbf{\methodtable{}} & \num[round-precision=2]{0.16718} & \fs \num[round-precision=2]{0.22066} & \nd \num[round-precision=2]{0.17408} & \num[round-precision=2]{0.41059} & \nd \num[round-precision=2]{0.23121} & \fs \num[round-precision=2]{0.26275} & \fs \num[round-precision=2]{0.05356} & \fs \nthree{0.21714714} \\
\bottomrule
\end{tabular}%
}
\caption{\textbf{Tracking performance on the DROID-W dataset~\cite{Li_2026droidw}} (ATE RMSE $\downarrow$ [m]).
Best results are highlighted as \colorbox{colorFst}{\textbf{first}}, \colorbox{colorSnd}{second}, and \colorbox{colorTrd}{third}.}
\label{tab:droidw_tracking}
\end{table*}

\noindent\textbf{Manipulated-object dynamics: Wild-SLAM MoCap.}
\method{} achieves the lowest average ATE on Wild-SLAM MoCap at 0.36\,cm, compared with 0.39\,cm for WildPose and 0.46\,cm for WildGS-SLAM (\tabref{tab:mocap_tracking}).
On \texttt{Table2}, which includes a table moved by a person, \method{} obtains an ATE of 0.5\,cm, compared with 1.0\,cm for WildPose and 2.7\,cm for DROID-W.
In \figref{fig:mask_comparison}, \method{} assigns high uncertainty to the moving table.
The DROID-W and WildGS-SLAM maps retain low uncertainty on parts of the table, while the WildPose mask also marks adjacent static content.

\noindent\textbf{Outdoor dynamics: DROID-W.}
The DROID-W benchmark evaluates tracking beyond controlled indoor RGB-D scenes.
\method{} and DROID-W obtain average ATEs of 0.217 and 0.230\,m, respectively, across seven sequences (\tabref{tab:droidw_tracking}).
The largest absolute improvement over DROID-W occurs on \texttt{Downtown 6}, where ATE decreases from 0.43 to 0.26\,m, while \texttt{Downtown 4} shows an increase from 0.32 to 0.41\,m.
In the \texttt{Downtown 5} example of \figref{fig:mask_comparison}, \method{} assigns high uncertainty to the moving truck, while low uncertainty remains on part of the truck in the DROID-W map.

\noindent\textbf{Unposed YouTube videos.}
Because the YouTube videos lack ground-truth camera trajectories, we present qualitative results instead of ATE.
In the subject-following video in \figref{fig:mask_comparison}, \method{} assigns high uncertainty to the foreground pedestrian, while DROID-W assigns low uncertainty to parts of the person.
Supplementary \secref{sec:supp_additional_uncertainty} provides further qualitative comparisons, including YouTube examples in \figref{fig:additional_youtube}, and Supplementary \secref{sec:supp_droidw_wildpose_comparison} examines DROID-W and WildPose.

\begin{figure*}[t]
\centering
\includegraphics[width=\textwidth]{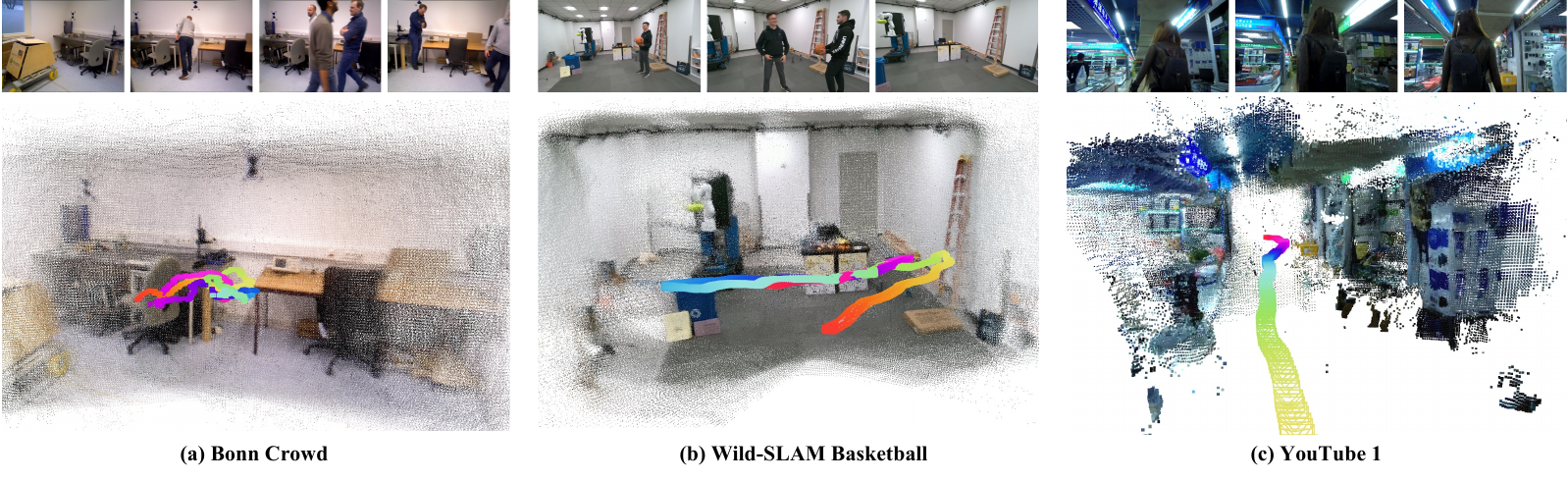}
\caption{\textbf{Examples of static scene reconstruction.}
Static point clouds and estimated camera trajectories recovered by \method{} on Bonn \texttt{Crowd}, Wild-SLAM \texttt{Basketball}, and \texttt{YouTube 1}.
The thumbnails show input frames containing dynamic objects.}
\label{fig:static_reconstruction}
\end{figure*}

\noindent\textbf{Online Uncertainty Adaptation.}
We fix the input at frame 40 and compare predictions from the shared predictor updated through frames 33, 40, and 108 (\figref{fig:x_uncertainty_evol}).
The predictor updated only through frame 33 already assigns high uncertainty to parts of the people in the later input frame.
After updates through frame 40, high uncertainty extends across all three people, including the partially visible person on the left, and is maintained after updates through frame 108.
This example is consistent with motion evidence from earlier frames informing predictions for a subsequent frame through the shared predictor.

\noindent\textbf{Static-scene reconstruction.}
To complement the tracking results, \figref{fig:static_reconstruction} shows the static point clouds and estimated camera trajectories recovered on Bonn, Wild-SLAM, and YouTube sequences.
The input-frame thumbnails show the dynamic content present during capture.

\subsection{Efficiency}

\noindent\textbf{Runtime protocol.}
We compute FPS as the number of input frames divided by total online tracking time.
All online computations are included, while visualization and trajectory filling are excluded for all methods.
The final map refinement of WildGS-SLAM is also excluded.
All methods are measured using an NVIDIA GeForce RTX 4090 GPU and 16 CPU cores of an AMD EPYC 9554 64-Core Processor.

\noindent\textbf{Runtime.}
\method{} processes the Bonn, TUM, and Wild-SLAM benchmarks at 10.56, 10.25, and 9.33 FPS, respectively (\tabref{tab:fps_comparison}).
Its throughput is 11--14\% lower than DROID-W while additionally computing optical-flow residuals for online uncertainty adaptation.
\method{} runs 24--29$\times$ faster than WildGS-SLAM, which also maintains and optimizes a Gaussian scene representation.
Supplementary \secref{sec:supp_runtime} provides the component-wise runtime breakdown.

\begin{table}[t]
\centering
\footnotesize
\setlength{\tabcolsep}{4pt}
\resizebox{0.7\columnwidth}{!}{%
\begin{tabular}{lrrr}
\toprule
Method & Bonn & TUM & Wild\\
\midrule
\textbf{\methodtable{}} & 10.56 & 10.25 & 9.33 \\
DROID-W~\cite{Li_2026droidw} & 12.25 & 11.88 & 10.47 \\
WildGS-SLAM~\cite{zheng2025fwildgsslam} & 0.39 & 0.35 & 0.39 \\
\bottomrule
\end{tabular}%
}
\caption{\textbf{Runtime comparison} (average FPS $\uparrow$).
FPS is computed as the total number of input frames divided by the total online tracking time.
``Wild'' denotes the Wild-SLAM dataset.}
\label{tab:fps_comparison}
\end{table}

\subsection{Ablation Study}
\label{sec:ablation}
\noindent\textbf{Learning from Flow Residuals.}
We evaluate whether learning uncertainty from flow residuals improves tracking compared with converting the same residual cue directly into correspondence weights (\tabref{tab:ablation}).
Rows (e)--(h) use raw residual thresholding, normalized residual thresholding, and soft normalized residual weighting.
Hard thresholding excludes pixels above a threshold, while soft weighting decreases their contribution with normalized residual magnitude.

For raw residual thresholding, pixels with $r_i(\bp)=\|\Delta\mathbf{f}_i(\bp)\|_2>\tau$ from \eqnref{eq:flow_residual_magnitude} are assigned zero correspondence weight.
For this comparison, residual magnitudes are expressed in input image pixels per input video frame.
Normalized residual thresholding applies the same rule to the normalized residual $y_i(\bp)$ from \eqnref{eq:quantile_residual}.
Soft normalized residual weighting uses
\begin{equation}
    w_i^{\mathrm{soft}}(\bp;\tau)
    =\max\left(0,1-\frac{y_i(\bp)}{\tau}\right),
    \label{eq:ablation_soft_weight}
\end{equation}
and replaces inverse-uncertainty scaling in \eqnref{eq:uncer_sigma} with the soft residual weight:
\begin{equation}
    \boldsymbol{\Sigma}_{ij}^{\mathrm{soft}}
    =\operatorname{diag}\!\left(\bw_{ij}\odot w_i^{\mathrm{soft}}\right),
\end{equation}
where $\odot$ denotes element-wise multiplication.

\method{} obtains lower average ATE than all tested direct-weighting configurations on the three datasets.
On Wild-SLAM, the best tested direct-weighting configuration yields 0.78\,cm, compared with 0.36\,cm for \method{}.
Supplementary \secref{sec:supp_additional_ablation} provides additional threshold-sensitivity results.

\noindent\textbf{System Components.}
Row (c) replaces the shared feature-conditioned predictor with a separately optimized uncertainty map for each keyframe, while retaining the same flow-residual supervision, uncertainty loss, and DBA weighting.
Average ATE increases on all three datasets, most notably from 0.36 to 5.25\,cm on Wild-SLAM.
This comparison supports using the shared feature-conditioned predictor and complements the qualitative changes shown in \figref{fig:x_uncertainty_evol}.

Rows (a), (b), and (d) remove uncertainty rescaling in BA, metric-depth regularization ($\gamma_d=0$ during initialization and local DBA), and the uncertainty prior ($\gamma_{\mathrm{prior}}=0$ in \eqnref{eq:uncer_loss}), respectively.
Each removal increases average ATE on all three datasets.
Wild-SLAM ATE increases from 0.36 to 2.72\,cm, consistent with the prior's role in counteracting uncertainty growth encouraged by the data term.

\noindent\textbf{Random Seed Sensitivity.}
We evaluate \method{} across ten seeds on Bonn, TUM, and Wild-SLAM.
These runs vary both predictor initialization and keyframe sampling during online updates.
The dataset averages show low variation across these runs (Supplementary \tabref{tab:supp_seed_sensitivity}), indicating stable dataset-level performance under the evaluated seed changes.

\begin{table}[t]
\centering
\tiny
\setlength{\tabcolsep}{2.5pt}
\resizebox{0.98\columnwidth}{!}{%
\begin{tabular}{lrrr}
\toprule
Method & Bonn $\downarrow$ & TUM $\downarrow$ & Wild $\downarrow$\\
\midrule
\textit{(a) w/o uncertainty-weighted BA} & 5.12 & 1.94 & 4.76\\
\textit{(b) w/o metric-depth regularization} & 3.80 & 1.64 & 4.64 \\
\textit{(c) w/o feature conditioning} & 3.09 & 1.60 & 5.25\\
\textit{(d) w/o uncertainty prior} & 3.16 & 1.52 & 2.72\\
\textit{(e) Raw residual thresholding ($\tau=8\,\mathrm{px/frame}$)} & 2.84 & 1.75 & 4.52\\
\textit{(f) Raw residual thresholding ($\tau=16\,\mathrm{px/frame}$)} & 2.88 & 1.65 & 4.78\\
\textit{(g) Normalized residual thresholding ($\tau=1.0$)} & 2.54 & 1.59 & 1.01\\
\textit{(h) Soft normalized residual weighting ($\tau=0.5$)} & 2.42 & 1.52 & 0.78\\
\midrule
\textbf{\methodtable{}} & \textbf{2.20} & \textbf{1.45} & \textbf{0.36}\\
\bottomrule
\end{tabular}%
}
\vspace{-2mm}
\caption{\textbf{Ablation study.}
ATE RMSE $\downarrow$ [cm] on Bonn, TUM, and Wild-SLAM (``Wild'').
Rows (a)--(d) remove or replace system components, while rows (e)--(h) use fixed residual-weighting rules.
Raw thresholds are measured in input image pixels per input video frame.
\secref{sec:ablation} describes the variants.}
\label{tab:ablation}
\vspace{-4mm}
\end{table}

\section{Conclusion}
\label{sec:conclusion}

We presented \method{}, a monocular dynamic SLAM system that uses flow residuals between estimated optical flow and fitted rigid flow as online supervision for feature-conditioned uncertainty.
The predicted uncertainty rescales correspondence confidence in DBA to reduce the influence of correspondences on moving objects.
The system requires neither predefined semantic classes nor a Gaussian scene representation.
Across Bonn, TUM, Wild-SLAM MoCap, and DROID-W, our method achieves the lowest average ATE among the compared methods on each benchmark.
On the evaluated indoor benchmarks, the system runs at around 10 FPS and substantially exceeds the throughput of WildGS-SLAM.

\noindent\textbf{Limitations.} The residual cue depends on a sufficiently reliable dominant camera-motion explanation.
During initialization, under severe motion blur, or when a moving foreground dominates the image, optical-flow estimates and rigid-flow fitting can be unreliable, weakening the residual supervision.
Incorporating longer-term motion consistency or complementary geometric priors is a promising direction for improving these cases.

\clearpage
\section*{LLM Usage Statement}
ChatGPT and Codex (OpenAI) were used to polish text throughout the main paper and supplementary material, assist with related-work review, and edit LaTeX tables and figure captions.
These tools were also used to revise and debug research code and analyze experimental results.
The authors remain responsible for the final code, analyses, citations, and scientific claims.

{\small
\bibliographystyle{ieeenat_fullname}
\bibliography{main}

@String(CVPR= {IEEE Conf. Comput. Vis. Pattern Recog.})

@String(ICCV= {Int. Conf. Comput. Vis.})

@String(CVPR  = {CVPR})

@String(ICCV  = {ICCV})

@article{umeyama1991least,
  title={Least-squares estimation of transformation parameters between two point patterns},
  author={Umeyama, Shinji},
  journal={IEEE Transactions on pattern analysis and machine intelligence},
  volume={13},
  number={4},
  pages={376--380},
  year={1991},
  publisher={IEEE}
}

@misc{grupp2017evo,
  title={evo: Python package for the evaluation of odometry and SLAM.},
  author={Grupp, Michael},
  howpublished={\url{https://github.com/MichaelGrupp/evo}},
  year={2017}
}

@inproceedings{newcombe2011dtam,
  title={DTAM: Dense tracking and mapping in real-time},
  author={Newcombe, Richard A and Lovegrove, Steven J and Davison, Andrew J},
  booktitle={2011 international conference on computer vision},
  pages={2320--2327},
  year={2011},
  organization={IEEE}
}

@inproceedings{engel2014lsdslam,
  title={LSD-SLAM: Large-scale direct monocular SLAM},
  author={Engel, Jakob and Sch{\"o}ps, Thomas and Cremers, Daniel},
  booktitle={European conference on computer vision},
  pages={834--849},
  year={2014},
  organization={Springer}
}

@article{engel2017dso,
  title={Direct sparse odometry},
  author={Engel, Jakob and Koltun, Vladlen and Cremers, Daniel},
  journal={IEEE transactions on pattern analysis and machine intelligence},
  volume={40},
  number={3},
  pages={611--625},
  year={2017},
  publisher={IEEE}
}

@inproceedings{izadi2011kinectfusion,
  title={Kinectfusion: real-time 3d reconstruction and interaction using a moving depth camera},
  author={Izadi, Shahram and Kim, David and Hilliges, Otmar and Molyneaux, David and Newcombe, Richard and Kohli, Pushmeet and Shotton, Jamie and Hodges, Steve and Freeman, Dustin and Davison, Andrew and others},
  booktitle={Proceedings of the 24th annual ACM symposium on User interface software and technology},
  pages={559--568},
  year={2011}
}

@article{whelan2016elasticfusion,
  title={ElasticFusion: Real-time dense SLAM and light source estimation},
  author={Whelan, Thomas and Salas-Moreno, Renato F and Glocker, Ben and Davison, Andrew J and Leutenegger, Stefan},
  journal={The International Journal of Robotics Research},
  volume={35},
  number={14},
  pages={1697--1716},
  year={2016},
  publisher={SAGE Publications Sage UK: London, England}
}

@inproceedings{zhou2018deeptam,
  title={Deeptam: Deep tracking and mapping},
  author={Zhou, Huizhong and Ummenhofer, Benjamin and Brox, Thomas},
  booktitle={European conference on computer vision},
  pages={851--868},
  year={2018},
  organization={Springer}
}

@inproceedings{bloesch2018codeslam,
  title={Codeslam-learning a compact, optimisable representation for dense visual slam},
  author={Bloesch, Michael and Czarnowski, Jan and Clark, Ronald and Leutenegger, Stefan and Davison, Andrew J},
  booktitle={2018 IEEE/CVF Conference on Computer Vision and Pattern Recognition},
  pages={2560--2568},
  year={2018},
  organization={IEEE}
}

@article{czarnowski2020deepfactors,
  title={Deepfactors: Real-time probabilistic dense monocular slam},
  author={Czarnowski, Jan and Laidlow, Tristan and Clark, Ronald and Davison, Andrew J},
  journal={IEEE Robotics and Automation Letters},
  volume={5},
  number={2},
  pages={721--728},
  year={2020},
  publisher={IEEE}
}

@inproceedings{Teed2020DeepV2D,
    title={DeepV2D: Video to Depth with Differentiable Structure from Motion},
    author={Zachary Teed and Jia Deng},
    booktitle={International Conference on Learning Representations},
    year={2020},
    url={https://openreview.net/forum?id=HJeO7RNKPr}
}

@article{teed2021droidslam,
  title={Droid-slam: Deep visual slam for monocular, stereo, and rgb-d cameras},
  author={Teed, Zachary and Deng, Jia},
  journal={Advances in neural information processing systems},
  volume={34},
  pages={16558--16569},
  year={2021}
}

@inproceedings{sucar2021imap,
  title={imap: Implicit mapping and positioning in real-time},
  author={Sucar, Edgar and Liu, Shikun and Ortiz, Joseph and Davison, Andrew J},
  booktitle={2021 IEEE/CVF International Conference on Computer Vision (ICCV)},
  pages={6209--6218},
  year={2021},
  organization={IEEE}
}

@inproceedings{zhu2022niceslam,
  title={Nice-slam: Neural implicit scalable encoding for slam},
  author={Zhu, Zihan and Peng, Songyou and Larsson, Viktor and Xu, Weiwei and Bao, Hujun and Cui, Zhaopeng and Oswald, Martin R and Pollefeys, Marc},
  booktitle={2022 IEEE/CVF Conference on Computer Vision and Pattern Recognition (CVPR)},
  pages={12776--12786},
  year={2022},
  organization={IEEE}
}

@inproceedings{sandstrom2023pointslam,
  title={Point-slam: Dense neural point cloud-based slam},
  author={Sandstr{\"o}m, Erik and Li, Yue and Van Gool, Luc and Oswald, Martin R},
  booktitle={2023 IEEE/CVF International Conference on Computer Vision (ICCV)},
  pages={18387--18398},
  year={2023},
  organization={IEEE}
}

@inproceedings{keetha2024splatam,
  title={Splatam: Splat, track \& map 3d gaussians for dense rgb-d slam},
  author={Keetha, Nikhil and Karhade, Jay and Jatavallabhula, Krishna Murthy and Yang, Gengshan and Scherer, Sebastian and Ramanan, Deva and Luiten, Jonathon},
  booktitle={2024 IEEE/CVF Conference on Computer Vision and Pattern Recognition (CVPR)},
  pages={21357--21366},
  year={2024},
  organization={IEEE}
}

@inproceedings{matsuki2024monogs,
  title={Gaussian splatting slam},
  author={Matsuki, Hidenobu and Murai, Riku and Kelly, Paul HJ and Davison, Andrew J},
  booktitle={2024 IEEE/CVF Conference on Computer Vision and Pattern Recognition (CVPR)},
  pages={18039--18048},
  year={2024},
  organization={IEEE}
}

@inproceedings{wang2024dust3r,
  title={Dust3r: Geometric 3d vision made easy},
  author={Wang, Shuzhe and Leroy, Vincent and Cabon, Yohann and Chidlovskii, Boris and Revaud, Jerome},
  booktitle={2024 IEEE/CVF Conference on Computer Vision and Pattern Recognition (CVPR)},
  pages={20697--20709},
  year={2024},
  organization={IEEE}
}

@inproceedings{leroy2024mast3r,
  title={Grounding image matching in 3d with mast3r},
  author={Leroy, Vincent and Cabon, Yohann and Revaud, J{\'e}r{\^o}me},
  booktitle={European conference on computer vision},
  pages={71--91},
  year={2024},
  organization={Springer}
}

@inproceedings{wang2025vggt,
  title={Vggt: Visual geometry grounded transformer},
  author={Wang, Jianyuan and Chen, Minghao and Karaev, Nikita and Vedaldi, Andrea and Rupprecht, Christian and Novotny, David},
  booktitle={2025 IEEE/CVF Conference on Computer Vision and Pattern Recognition (CVPR)},
  pages={5294--5306},
  year={2025},
  organization={IEEE}
}

@inproceedings{deng2026vggtlong,
  title={Vggt-long: Chunk it, loop it, align it--pushing vggt’s limits on kilometer-scale long rgb sequences},
  author={Deng, Kai and Ti, Zexin and Xu, Jiawei and Yang, Jian and Xie, Jin},
  booktitle={2026 IEEE International Conference on Robotics and Automation (ICRA)},
  pages={5446--5453},
  year={2026},
  organization={IEEE}
}

@inproceedings{wang2026pi,
  title={{$\pi^3$: Permutation-Equivariant Visual Geometry Learning}},
  author={Wang, Yifan and Zhou, Jianjun and Zhu, Haoyi and Chang, Wenzheng and Zhou, Yang and Li, Zizun and Chen, Junyi and Pang, Jiangmiao and Shen, Chunhua and He, Tong},
  booktitle={International Conference on Learning Representations},
  volume={2026},
  pages={10481--10497},
  year={2026}
}

@misc{pilongcode2025pi-long,
  title = {Pi-Long: Extending $\pi^3$'s Capabilities on Kilometer-scale with the Framework of VGGT-Long},
  author = {{VGGT-Long Authors} and {$\pi^3$ Authors}},
  howpublished = {\url{https://github.com/DengKaiCQ/Pi-Long}},
  year = {2025},
  note = {GitHub repository}
}

@inproceedings{wang2026vggtomega,
  title     = {{VGGT-$\Omega$}},
  author    = {Jianyuan Wang and Minghao Chen and Shangzhan Zhang and Nikita Karaev and Johannes Sch{\"o}nberger and Patrick Labatut and Piotr Bojanowski and David Novotny and Andrea Vedaldi and Christian Rupprecht},
  booktitle = {Proceedings of the IEEE/CVF Conference on Computer Vision and Pattern Recognition (CVPR)},
  year      = {2026}
}

@inproceedings{ICLR2026da3,
 author = {Lin, Haotong and Chen, Sili and Liew, Jun Hao and Chen, Donny Y. and Li, Zhenyu and Zhao, Yang and Peng, Sida and Guo, Hengkai and Zhou, Xiaowei and Shi, Guang and Feng, Jiashi and Kang, Bingyi},
 booktitle = {International Conference on Learning Representations},
 editor = {C. Vondrick and B. Hariharan and C. Raffel and L. Pinto and D. Yang and A. Faust},
 pages = {141261--141285},
 title = {Depth Anything 3: Recovering the Visual Space from Any Views},
 url = {https://proceedings.iclr.cc/paper_files/paper/2026/file/e4cd50120b6d7e8daff1749d6bbaa889-Paper-Conference.pdf},
 volume = {2026},
 year = {2026}
}

@inproceedings{murai2025mast3rslam,
  title={Mast3r-slam: Real-time dense slam with 3d reconstruction priors},
  author={Murai, Riku and Dexheimer, Eric and Davison, Andrew J},
  booktitle={2025 IEEE/CVF Conference on Computer Vision and Pattern Recognition (CVPR)},
  pages={16695--16705},
  year={2025},
  organization={IEEE}
}

@inproceedings{scona2018staticfusion,
  title={Staticfusion: Background reconstruction for dense rgb-d slam in dynamic environments},
  author={Scona, Raluca and Jaimez, Mariano and Petillot, Yvan R and Fallon, Maurice and Cremers, Daniel},
  booktitle={2018 IEEE international conference on robotics and automation (ICRA)},
  pages={3849--3856},
  year={2018},
  organization={IEEE}
}

@inproceedings{palazzolo2019refusion,
  title={ReFusion: 3D reconstruction in dynamic environments for RGB-D cameras exploiting residuals},
  author={Palazzolo, Emanuele and Behley, Jens and Lottes, Philipp and Giguere, Philippe and Stachniss, Cyrill},
  booktitle={2019 IEEE/RSJ International Conference on Intelligent Robots and Systems (IROS)},
  pages={7855--7862},
  year={2019},
  organization={IEEE}
}

@inproceedings{yu2018dsslam,
  title={DS-SLAM: A semantic visual SLAM towards dynamic environments},
  author={Yu, Chao and Liu, Zuxin and Liu, Xin-Jun and Xie, Fugui and Yang, Yi and Wei, Qi and Fei, Qiao},
  booktitle={2018 IEEE/RSJ international conference on intelligent robots and systems (IROS)},
  pages={1168--1174},
  year={2018},
  organization={IEEE}
}

@article{bescos2018dynaslam,
  title={DynaSLAM: Tracking, mapping, and inpainting in dynamic scenes},
  author={Bescos, Berta and F{\'a}cil, Jos{\'e} M and Civera, Javier and Neira, Jos{\'e}},
  journal={IEEE robotics and automation letters},
  volume={3},
  number={4},
  pages={4076--4083},
  year={2018},
  publisher={IEEE}
}

@article{huang2025vipe,
  title={Vipe: Video pose engine for 3d geometric perception},
  author={Huang, Jiahui and Zhou, Qunjie and Rabeti, Hesam and Korovko, Aleksandr and Ling, Huan and Ren, Xuanchi and Shen, Tianchang and Gao, Jun and Slepichev, Dmitry and Lin, Chen-Hsuan and others},
  journal={arXiv preprint arXiv:2508.10934},
  year={2025}
}

@inproceedings{zhong2018detectslam,
  title={Detect-SLAM: Making object detection and SLAM mutually beneficial},
  author={Zhong, Fangwei and Wang, Sheng and Zhang, Ziqi and Wang, Yizhou},
  booktitle={2018 IEEE winter conference on applications of computer vision (WACV)},
  pages={1001--1010},
  year={2018},
  organization={IEEE}
}

@inproceedings{zhang2020flowfusion,
  title={Flowfusion: Dynamic dense rgb-d slam based on optical flow},
  author={Zhang, Tianwei and Zhang, Huayan and Li, Yang and Nakamura, Yoshihiko and Zhang, Lei},
  booktitle={2020 IEEE international conference on robotics and automation (ICRA)},
  pages={7322--7328},
  year={2020},
  organization={IEEE}
}

@article{cheng2019improving,
  title={Improving monocular visual SLAM in dynamic environments: An optical-flow-based approach},
  author={Cheng, Jiyu and Sun, Yuxiang and Meng, Max Q-H},
  journal={Advanced Robotics},
  volume={33},
  number={12},
  pages={576--589},
  year={2019},
  publisher={Taylor \& Francis}
}

@article{jiang2024rodynslam,
  title={Rodyn-slam: Robust dynamic dense rgb-d slam with neural radiance fields},
  author={Jiang, Haochen and Xu, Yueming and Li, Kejie and Feng, Jianfeng and Zhang, Li},
  journal={IEEE Robotics and Automation Letters},
  volume={9},
  number={9},
  pages={7509--7516},
  year={2024},
  publisher={IEEE}
}

@article{ruan2023dnslam,
  title={Dn-slam: A visual slam with orb features and nerf mapping in dynamic environments},
  author={Ruan, Chenyu and Zang, Qiuyu and Zhang, Kehua and Huang, Kai},
  journal={IEEE Sensors Journal},
  volume={24},
  number={4},
  pages={5279--5287},
  year={2023},
  publisher={IEEE}
}

@article{schischka2024dynamon,
  title={Dynamon: Motion-aware fast and robust camera localization for dynamic neural radiance fields},
  author={Schischka, Nicolas and Schieber, Hannah and Karaoglu, Mert Asim and Gorgulu, Melih and Gr{\"o}tzner, Florian and Ladikos, Alexander and Navab, Nassir and Roth, Daniel and Busam, Benjamin},
  journal={IEEE Robotics and Automation Letters},
  volume={10},
  number={1},
  pages={548--555},
  year={2024},
  publisher={IEEE}
}

@InProceedings{Wang_2026flow4dgsslam,
    author    = {Wang, Yunsong and Lee, Gim Hee},
    title     = {Flow4DGS-SLAM: Optical Flow-Guided 4D Gaussian Splatting SLAM},
    booktitle = {Proceedings of the IEEE/CVF Conference on Computer Vision and Pattern Recognition (CVPR)},
    month     = {June},
    year      = {2026},
    pages     = {33364-33373}
}

@INPROCEEDINGS{shen2023dytanvo,
  author={Shen, Shihao and Cai, Yilin and Wang, Wenshan and Scherer, Sebastian},
  booktitle={2023 IEEE International Conference on Robotics and Automation (ICRA)}, 
  title={DytanVO: Joint Refinement of Visual Odometry and Motion Segmentation in Dynamic Environments}, 
  year={2023},
  volume={},
  number={},
  pages={4048-4055},
  doi={10.1109/ICRA48891.2023.10161306}}

@inproceedings{newcombe2015dynamicfusion,
  title={Dynamicfusion: Reconstruction and tracking of non-rigid scenes in real-time},
  author={Newcombe, Richard A and Fox, Dieter and Seitz, Steven M},
  booktitle={Proceedings of the IEEE conference on computer vision and pattern recognition},
  pages={343--352},
  year={2015}
}

@inproceedings{runz2017cofusion,
  title={Co-fusion: Real-time segmentation, tracking and fusion of multiple objects},
  author={R{\"u}nz, Martin and Agapito, Lourdes},
  booktitle={2017 IEEE International Conference on Robotics and Automation (ICRA)},
  pages={4471--4478},
  year={2017},
  organization={IEEE}
}

@inproceedings{runz2018maskfusion,
  title={Maskfusion: Real-time recognition, tracking and reconstruction of multiple moving objects},
  author={Runz, Martin and Buffier, Maud and Agapito, Lourdes},
  booktitle={2018 IEEE international symposium on mixed and augmented reality (ISMAR)},
  pages={10--20},
  year={2018},
  organization={IEEE}
}

@inproceedings{barsan2018dynslam,
  title={Robust dense mapping for large-scale dynamic environments},
  author={B{\^a}rsan, Ioan Andrei and Liu, Peidong and Pollefeys, Marc and Geiger, Andreas},
  booktitle={2018 IEEE International Conference on Robotics and Automation (ICRA)},
  pages={7510--7517},
  year={2018},
  organization={IEEE}
}

@inproceedings{chen2024leapvo,
  title={Leap-vo: Long-term effective any point tracking for visual odometry},
  author={Chen, Weirong and Chen, Le and Wang, Rui and Pollefeys, Marc},
  booktitle={2024 IEEE/CVF Conference on Computer Vision and Pattern Recognition (CVPR)},
  pages={19844--19853},
  year={2024},
  organization={IEEE}
}

@inproceedings{zhao2022particlesfm,
  title={Particlesfm: Exploiting dense point trajectories for localizing moving cameras in the wild},
  author={Zhao, Wang and Liu, Shaohui and Guo, Hengkai and Wang, Wenping and Liu, Yong-Jin},
  booktitle={European Conference on Computer Vision},
  pages={523--542},
  year={2022},
  organization={Springer}
}

@inproceedings{zhang2022casualsam,
  title={Structure and motion from casual videos},
  author={Zhang, Zhoutong and Cole, Forrester and Li, Zhengqi and Rubinstein, Michael and Snavely, Noah and Freeman, William T},
  booktitle={European Conference on Computer Vision},
  pages={20--37},
  year={2022},
  organization={Springer}
}

@inproceedings{li2025megasam,
  title={Megasam: Accurate, fast, and robust structure and motion from casual dynamic videos},
  author={Li, Zhengqi and Tucker, Richard and Cole, Forrester and Wang, Qianqian and Jin, Linyi and Ye, Vickie and Kanazawa, Angjoo and Holynski, Aleksander and Snavely, Noah},
  booktitle={2025 IEEE/CVF Conference on Computer Vision and Pattern Recognition (CVPR)},
  pages={10486--10496},
  year={2025},
  organization={IEEE}
}

@inproceedings{zhang2025monst3r,
  title={Monst3r: A simple approach for estimating geometry in the presence of motion},
  author={Zhang, Junyi and Herrmann, Charles and Hur, Junhwa and Jampani, Varun and Cole, Forrester and Sun, Deqing and Yang, Ming-Hsuan and others},
  booktitle={International Conference on Learning Representations},
  volume={2025},
  pages={82863--82886},
  year={2025}
}

@inproceedings{chen2025easi3r,
  title={Easi3r: Estimating disentangled motion from dust3r without training},
  author={Chen, Xingyu and Chen, Yue and Xiu, Yuliang and Geiger, Andreas and Chen, Anpei},
  booktitle={2025 IEEE/CVF International Conference on Computer Vision (ICCV)},
  pages={9158--9168},
  year={2025},
  organization={IEEE}
}

@inproceedings{zheng2026WildPose,
      author    = {Zheng, Jianhao and Zhu, Liyuan and Zhu, Zihan and Armeni, Iro},
      title     = {WildPose: A Unified Framework for Robust Pose Estimation in the Wild},
      booktitle = {Proceedings of the IEEE/CVF Conference on Computer Vision and Pattern Recognition (CVPR)},
      year      = {2026}
    }

@article{xu2024dgslam,
  title={Dg-slam: Robust dynamic gaussian splatting slam with hybrid pose optimization},
  author={Xu, Yueming and Jiang, Haochen and Xiao, Zhongyang and Feng, Jianfeng and Zhang, Li},
  journal={Advances in Neural Information Processing Systems},
  volume={37},
  pages={51577--51596},
  year={2024}
}

@article{wu2025addslam,
  title={ADD-SLAM: Adaptive dynamic dense SLAM with Gaussian splatting},
  author={Wu, Wenhua and Su, Chenpeng and Zhu, Siting and Deng, Tianchen and Liu, Zhe and Wang, Hesheng},
  journal={arXiv e-prints},
  pages={arXiv--2505},
  year={2025}
}

@article{liu2025sddslam,
  title={SDD-SLAM: Semantic-driven dynamic SLAM with Gaussian splatting},
  author={Liu, Haosong and Wang, Long and Luo, Haiyong and Zhao, Fang and Chen, Runze and Chen, Yushi and Xiao, Mingyu and Yan, Jiaquan and Luo, Dan},
  journal={IEEE Robotics and Automation Letters},
  volume={10},
  number={6},
  pages={5721--5728},
  year={2025},
  publisher={IEEE}
}

@inproceedings{li20254dgsslam,
  title={4d gaussian splatting slam},
  author={Li, Yanyan and Fang, Youxu and Zhu, Zunjie and Li, Kunyi and Ding, Yong and Tombari, Federico},
  booktitle={2025 IEEE/CVF International Conference on Computer Vision (ICCV)},
  pages={25019--25028},
  year={2025},
  organization={IEEE}
}

@inproceedings{zheng2025fwildgsslam,
  title={Wildgs-slam: Monocular gaussian splatting slam in dynamic environments},
  author={Zheng, Jianhao and Zhu, Zihan and Bieri, Valentin and Pollefeys, Marc and Peng, Songyou and Armeni, Iro},
  booktitle={2025 IEEE/CVF Conference on Computer Vision and Pattern Recognition (CVPR)},
  pages={11461--11471},
  year={2025},
  organization={IEEE}
}

@InProceedings{Li_2026droidw,
    author    = {Li, Moyang and Zhu, Zihan and Pollefeys, Marc and Barath, Daniel},
    title     = {DROID-SLAM in the Wild},
    booktitle = {Proceedings of the IEEE/CVF Conference on Computer Vision and Pattern Recognition (CVPR)},
    month     = {June},
    year      = {2026},
    pages     = {36498-36508}
}

@misc{du2026flotsslam,
  title = {{FLoTS-SLAM}: Optical Flow-Derived Uncertainty for Monocular Dynamic {SLAM} with Two-Stage Optimization},
  author = {Du, Haorui and Zhou, Lipu},
  year = {2026},
  eprint = {2610.23496},
  archivePrefix = {arXiv},
  primaryClass = {cs.RO},
  url = {https://arxiv.org/abs/2610.23496}
}

@inproceedings{ren2024nerfonthego,
  title={Nerf on-the-go: Exploiting uncertainty for distractor-free nerfs in the wild},
  author={Ren, Weining and Zhu, Zihan and Sun, Boyang and Chen, Jiaqi and Pollefeys, Marc and Peng, Songyou},
  booktitle={2024 IEEE/CVF Conference on Computer Vision and Pattern Recognition (CVPR)},
  pages={8931--8940},
  year={2024},
  organization={IEEE}
}

@article{sabour2025spotlesssplats,
  title={Spotlesssplats: Ignoring distractors in 3d gaussian splatting},
  author={Sabour, Sara and Goli, Lily and Kopanas, George and Matthews, Mark and Lagun, Dmitry and Guibas, Leonidas and Jacobson, Alec and Fleet, David and Tagliasacchi, Andrea},
  journal={ACM Transactions on Graphics},
  volume={44},
  number={2},
  pages={1--11},
  year={2025},
  publisher={ACM New York, NY}
}

@article{kulhanek2024wildgaussians,
  title={Wildgaussians: 3d gaussian splatting in the wild},
  author={Kulhanek, Jonas and Peng, Songyou and Kukelova, Zuzana and Pollefeys, Marc and Sattler, Torsten},
  journal={arXiv preprint arXiv:2407.08447},
  year={2024}
}

@inproceedings{sturm2012tum,
  title={A Benchmark for the Evaluation of RGB-D SLAM Systems},
  author={Sturm, Juergen and Engelhard, Nikolas and Endres, Felix and Burgard, Wolfram and Cremers, Daniel},
  booktitle={IEEE/RSJ International Conference on Intelligent Robots and Systems},
  year={2012}
}

@article{oquab2024dinov2,
title={{DINO}v2: Learning Robust Visual Features without Supervision},
author={Maxime Oquab and Timoth{\'e}e Darcet and Th{\'e}o Moutakanni and Huy V. Vo and Marc Szafraniec and Vasil Khalidov and Pierre Fernandez and Daniel HAZIZA and Francisco Massa and Alaaeldin El-Nouby and Mido Assran and Nicolas Ballas and Wojciech Galuba and Russell Howes and Po-Yao Huang and Shang-Wen Li and Ishan Misra and Michael Rabbat and Vasu Sharma and Gabriel Synnaeve and Hu Xu and Herve Jegou and Julien Mairal and Patrick Labatut and Armand Joulin and Piotr Bojanowski},
journal={Transactions on Machine Learning Research},
issn={2835-8856},
year={2024},
url={https://openreview.net/forum?id=a68SUt6zFt},
note={}
}

@inproceedings{yue2024fit3d,
  title={Improving 2d feature representations by 3d-aware fine-tuning},
  author={Yue, Yuanwen and Das, Anurag and Engelmann, Francis and Tang, Siyu and Lenssen, Jan Eric},
  booktitle={European Conference on Computer Vision},
  pages={57--74},
  year={2024},
  organization={Springer}
}

@article{hu2024metric3d,
  title={Metric3D v2: A Versatile Monocular Geometric Foundation Model for Zero-shot Metric Depth and Surface Normal Estimation},
  author={Hu, Mu and Yin, Wei and Zhang, Chi and Cai, Zhipeng and Long, Xiaoxiao and Chen, Hao and Wang, Kaixuan and Yu, Gang and Shen, Chunhua and Shen, Shaojie},
  journal={arXiv preprint arXiv:2404.15506},
  year={2024}
}

@inproceedings{bargatin2025memfof,
  title={Memfof: High-resolution training for memory-efficient multi-frame optical flow estimation},
  author={Bargatin, Vladislav and Chistov, Egor and Yakovenko, Alexander and Vatolin, Dmitriy},
  booktitle={2025 IEEE/CVF International Conference on Computer Vision (ICCV)},
  pages={1--10},
  year={2025},
  organization={IEEE}
}
}

\clearpage
\renewcommand{\thesection}{\Alph{section}}
\renewcommand{\thetable}{\Alph{table}}
\renewcommand{\thefigure}{\Alph{figure}}
\setcounter{section}{0}
\setcounter{table}{0}
\setcounter{figure}{0}

\maketitlesupplementary

\section{Overview}
\label{sec:supp_overview}

This supplementary material is organized as follows:
\begin{itemize}[leftmargin=*]
    \item Additional experiments on residual-weighting thresholds, feature encoders, random seed sensitivity, and baseline comparisons are presented in \secref{sec:supp_additional_experiments}.
    \item Details of feature and flow extraction, robust camera-motion fitting, and online uncertainty learning are provided in \secref{sec:supp_implementation}.
    \item A breakdown of processing time across components and datasets is reported in \secref{sec:supp_runtime}.
    \item Further uncertainty comparisons on Bonn, TUM, Wild-SLAM, DROID-W, and YouTube videos are provided in \secref{sec:supp_additional_uncertainty}.
\end{itemize}

\section{Additional Experiments}
\label{sec:supp_additional_experiments}

\subsection{Additional Ablation Study}
\label{sec:supp_additional_ablation}

These ablations use seed 43 and the same eight Bonn, four TUM, and ten Wild-SLAM scenes under the main evaluation protocol.
We report the mean of scene-level ATE RMSE within each dataset.

\paragraph{Threshold Sensitivity of Residual Weighting.}
We vary the threshold $\tau$ in the direct residual-weighting configurations from \secref{sec:ablation}, while keeping the learned \method{} configuration unchanged.
\tabref{tab:supp_threshold_ablation} shows that direct weighting based on normalized residuals yields lower average ATE than raw residual thresholding across the tested configurations.
\method{} further reduces average ATE on all three datasets, including Wild-SLAM ($0.36$ vs.\ $0.78$\,cm for the best tested direct-weighting configuration).
These results suggest a benefit from learning uncertainty rather than directly weighting correspondences using normalized residuals.
\begin{table}[!ht]
\centering
\tiny
\setlength{\tabcolsep}{2.5pt}
\resizebox{0.98\columnwidth}{!}{%
\begin{tabular}{lrrr}
\toprule
Method & Bonn $\downarrow$ & TUM $\downarrow$ & Wild $\downarrow$\\
\midrule
\textit{Raw residual thresholding ($\tau = 8\,\mathrm{px/frame}$)} & 2.84 & 1.75 & 4.52\\
\textit{Raw residual thresholding ($\tau = 16\,\mathrm{px/frame}$)} & 2.88 & 1.65 & 4.78\\
\textit{Normalized residual thresholding ($\tau = 0.5$)} & 2.54 & 1.59 & 0.82\\
\textit{Normalized residual thresholding ($\tau = 0.7$)} & 2.54 & 1.59 & 1.53\\
\textit{Normalized residual thresholding ($\tau = 1.0$)} & 2.54 & 1.59 & 1.01\\
\textit{Soft normalized residual weighting ($\tau = 0.5$)} & 2.42 & 1.52 & 0.78\\
\textit{Soft normalized residual weighting ($\tau = 0.7$)} & 2.54 & 1.52 & 1.21\\
\textit{Soft normalized residual weighting ($\tau = 1.0$)} & 2.53 & 1.47 & 1.36\\
\midrule
\textbf{\methodtable{}} & \textbf{2.20} & \textbf{1.45} & \textbf{0.36}\\
\bottomrule
\end{tabular}%
}
\vspace{-2mm}
\caption{\textbf{Threshold sensitivity of residual weighting.}
ATE RMSE $\downarrow$ [cm] on Bonn, TUM, and Wild-SLAM (``Wild'').
Raw residual thresholds are reported in input image pixels per input video frame.}
\label{tab:supp_threshold_ablation}
\vspace{-2mm}
\end{table}

\paragraph{Feature Encoder Ablation.}
We compare FiT3D features with pretrained DINOv2 ViT-S/14 with registers (\texttt{dinov2\_vits14\_reg}) and DINOv3 ViT-S/16 (\texttt{dinov3-vits16-pretrain-lvd1689m}) to assess sensitivity to the choice of visual features.
All backbones remain frozen and provide 384-channel features.
The uncertainty head, online learning settings, and BA settings are fixed.
\tabref{tab:supp_feature_encoder_ablation} shows similar dataset-level tracking accuracy across the three encoders.
This suggests limited dependence on FiT3D refinement under the evaluated settings.

\subsection{Random Seed Sensitivity}
\label{sec:supp_seed_sensitivity}
\begin{figure}[t]
\centering
\includegraphics[width=\columnwidth]{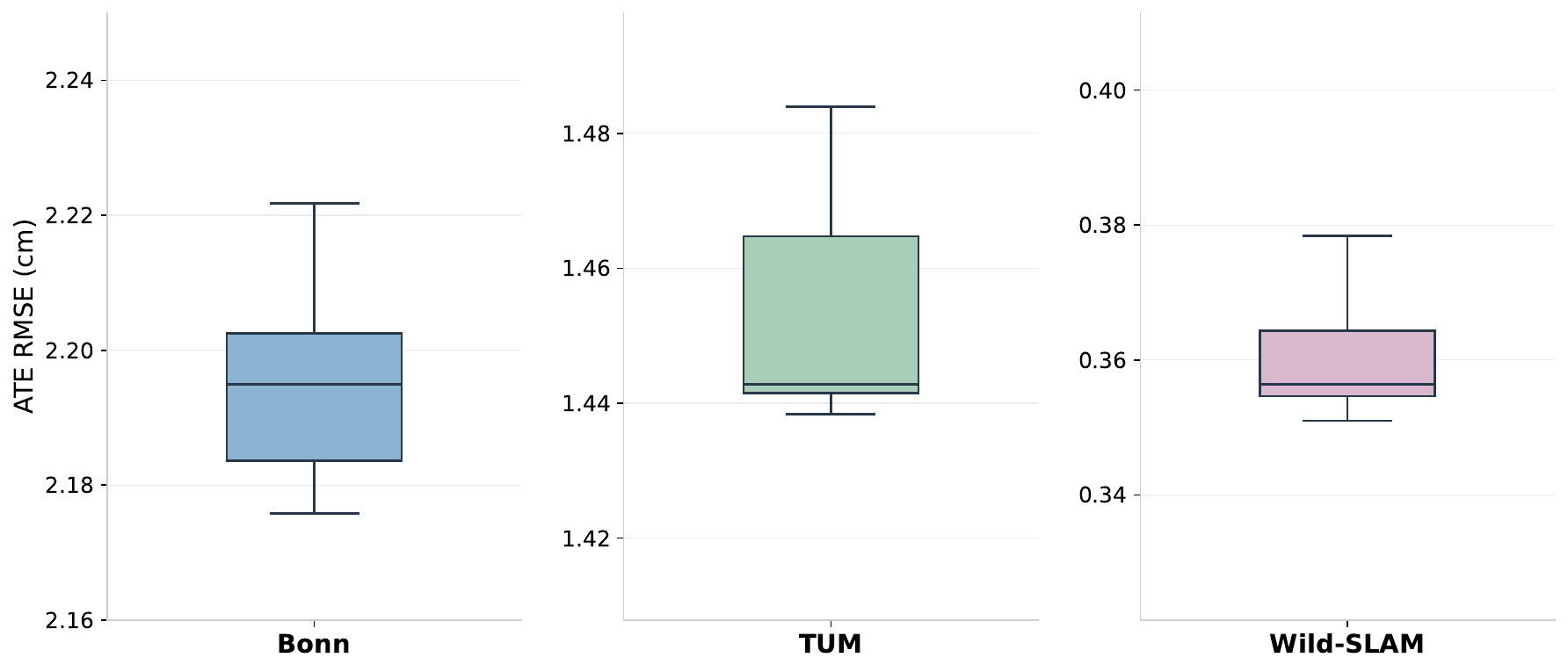}
\caption{\textbf{Random seed sensitivity of \method{}.}
Each box shows the interquartile range of dataset-level ATE RMSE across seeds 0--9, with the median marked by the central line.
Whiskers extend to the most extreme observations within $1.5$ times the interquartile range.}
\label{fig:x_seed_sensitivity}
\end{figure}

Online uncertainty learning involves random initialization of the predictor's feature coefficients and random sampling of registered keyframes.
While the main comparisons use seed 43 for \method{} and all baselines, we additionally evaluate \method{} with seeds 0--9 on Bonn, TUM, and Wild-SLAM under the same protocol.
\tabref{tab:supp_seed_sensitivity} and \figref{fig:x_seed_sensitivity} summarize the dataset-level average ATE values across seeds.
The low variation indicates consistent dataset-level tracking performance across the evaluated seeds.
\begin{table}[t]
\centering
\small
\begin{tabular}{lc}
\toprule
Dataset & Mean $\pm$ Std (cm) \\
\midrule
Bonn & $2.1947 \pm 0.0137$ \\
TUM & $1.4522 \pm 0.0169$ \\
Wild-SLAM & $0.3605 \pm 0.0099$ \\
\bottomrule
\end{tabular}
\caption{\textbf{Random seed sensitivity.}
For each dataset, we report the mean and standard deviation [cm] of the ten dataset averages of \method{}, one per seed from 0--9.
Each dataset average is the arithmetic mean of its sequence-level ATE RMSE values under the same evaluation protocol as the main results.}
\label{tab:supp_seed_sensitivity}
\end{table}

\begin{table}[t]
\centering
\small
\begin{tabular}{lrrr}
\toprule
Feature encoder & Bonn $\downarrow$ & TUM $\downarrow$ & Wild $\downarrow$ \\
\midrule
DINOv2 & \navg{2.229} & \navg{1.453} & \navg{0.383} \\
DINOv3 & \navg{2.210} & \navg{1.558} & \navg{0.389} \\
\midrule
\textbf{FiT3D (Ours)} & \textbf{2.20} & \textbf{1.45} & \textbf{0.36} \\
\bottomrule
\end{tabular}
\vspace{-2mm}
\caption{\textbf{Feature encoder ablation.}
ATE RMSE $\downarrow$ [cm] on Bonn, TUM, and Wild-SLAM (``Wild'') using different visual features for online uncertainty prediction.}
\label{tab:supp_feature_encoder_ablation}
\vspace{-2mm}
\end{table}

\subsection{Comparison with Feed-Forward Reconstruction Models}
\label{sec:supp_long_sequence_comparison}
To complement the comparisons with dynamic SLAM methods, we evaluate the camera trajectory accuracy of recent feed-forward reconstruction models equipped with long-sequence processing pipelines.
We use the released VGGT-Long~\cite{deng2026vggtlong} and Pi-Long~\cite{wang2026pi,pilongcode2025pi-long} implementations and DA3-Streaming from the official Depth Anything 3~\cite{ICLR2026da3} repository.
For VGGT-$\Omega$-Long~\cite{wang2026vggtomega,deng2026vggtlong}, we adapt VGGT-Long by replacing its reconstruction backbone and checkpoint with \texttt{VGGT-Omega-1B-416-Reproduction} and using the corresponding 416-resolution preprocessing, while retaining the chunking and alignment procedure.

All four comparison configurations use chunks of 60 input frames, an overlap of 30 frames, and Sim(3) alignment between chunks.
We retain VGGT-Long's preprocessing from the evaluated implementation and use Pi3 with an image width of 504 for Pi-Long.
For DA3-Streaming, we override the base configuration's chunk size and overlap using a 24\,GB evaluation configuration.

All methods receive the same input frames and produce complete trajectories for the 22 sequences from Bonn, TUM, and Wild-SLAM.
For evaluation, we apply a single seven-degree-of-freedom Sim(3) alignment between each complete estimated trajectory and its reference and compute ATE RMSE over the same evaluation timestamps.
The overall score is the arithmetic mean of the sequence-level ATE RMSE values over all 22 sequences.
\tabref{tab:supp_long_sequence_comparison} shows that \method{} achieves the lowest average ATE on each dataset and overall under this protocol, with the largest relative reduction in ATE compared with the best-performing alternative on Wild-SLAM.
\begin{table}[t]
\centering
\resizebox{\columnwidth}{!}{%
\begin{tabular}{lrrr|r}
\toprule
Method & Bonn & TUM & Wild & Overall \\
\midrule
VGGT-Long~\cite{deng2026vggtlong} & 0.0645 & 0.2220 & 0.1135 & 0.1154 \\
Pi-Long~\cite{wang2026pi,pilongcode2025pi-long} & 0.1109 & 0.1296 & 0.0710 & 0.0962 \\
DA3-Streaming~\cite{ICLR2026da3} & 0.0517 & 0.1365 & 0.0714 & 0.0761 \\
{VGGT-$\Omega$-Long~\cite{wang2026vggtomega,deng2026vggtlong}} & 0.0546 & 0.1442 & 0.0510 & 0.0693 \\
\textbf{\methodtable{}} & \textbf{0.0220} & \textbf{0.0145} & \textbf{0.0036} & \textbf{0.0123} \\
\bottomrule
\end{tabular}%
}
\vspace{-2mm}
\caption{\textbf{Full-trajectory camera pose evaluation of feed-forward reconstruction models.}
We report ATE RMSE $\downarrow$ [m] on Bonn, TUM, and Wild-SLAM.
VGGT-$\Omega$-Long denotes our adaptation of VGGT-Long to VGGT-$\Omega$.
}
\label{tab:supp_long_sequence_comparison}
\vspace{-2mm}
\end{table}

\subsection{Comparison with DROID-W and WildPose}
\label{sec:supp_droidw_wildpose_comparison}
\begin{figure}[t]
\centering
\includegraphics[width=0.95\columnwidth]{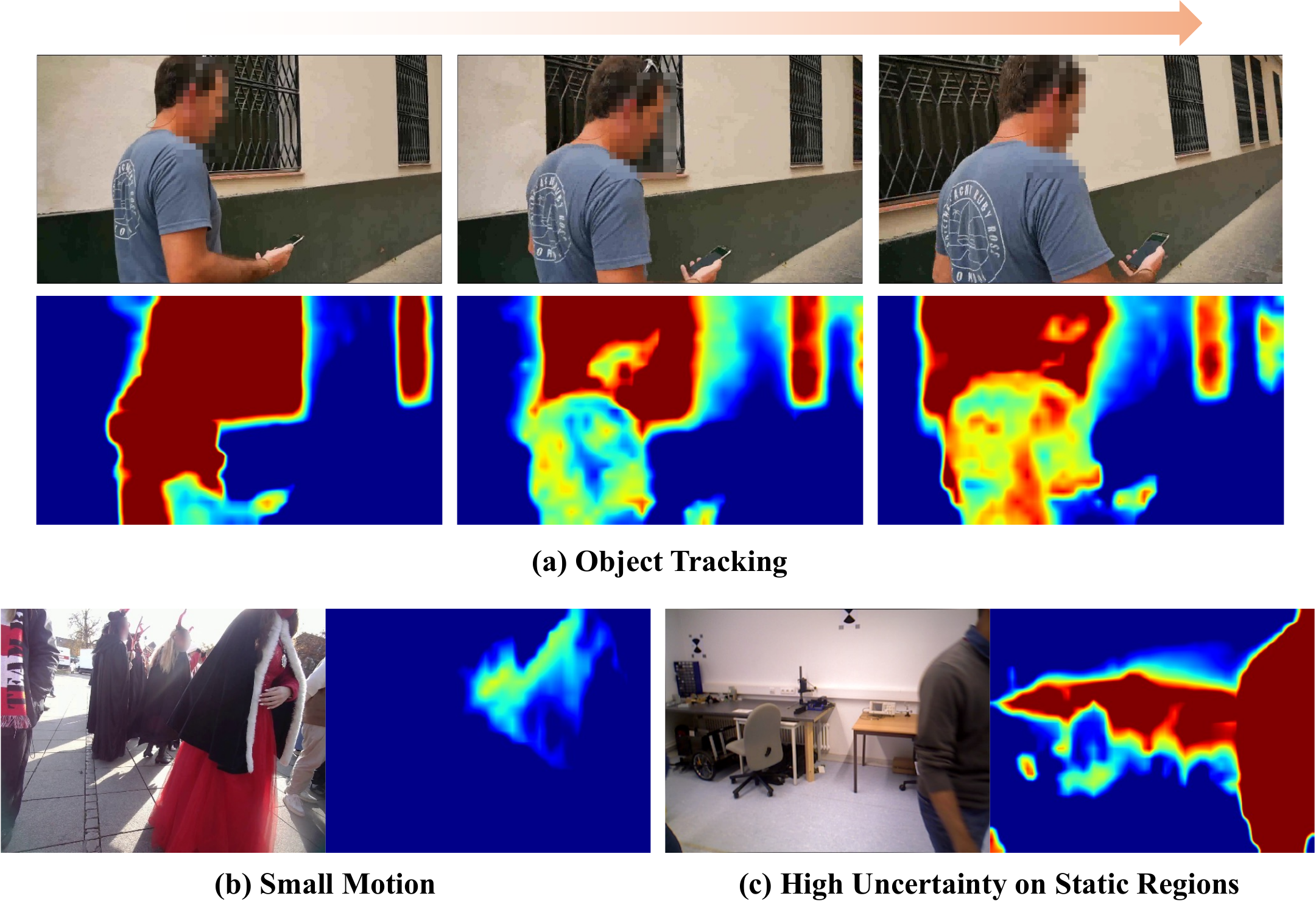}
\caption{\textbf{DROID-W uncertainty estimates in challenging scenes.}
(a) In a subject-following shot, the camera moves with the pedestrian, maintaining a similar image location across consecutive frames. 
DROID-W assigns the moving subject low uncertainty.
(b) A slowly moving person receives low uncertainty under weak relative motion.
(c) High uncertainty extends beyond the moving foreground.}
\label{fig:x_comparison_droidw}
\vspace{-2mm}
\end{figure}

\begin{figure}[t]
\centering
\includegraphics[width=0.95\columnwidth]{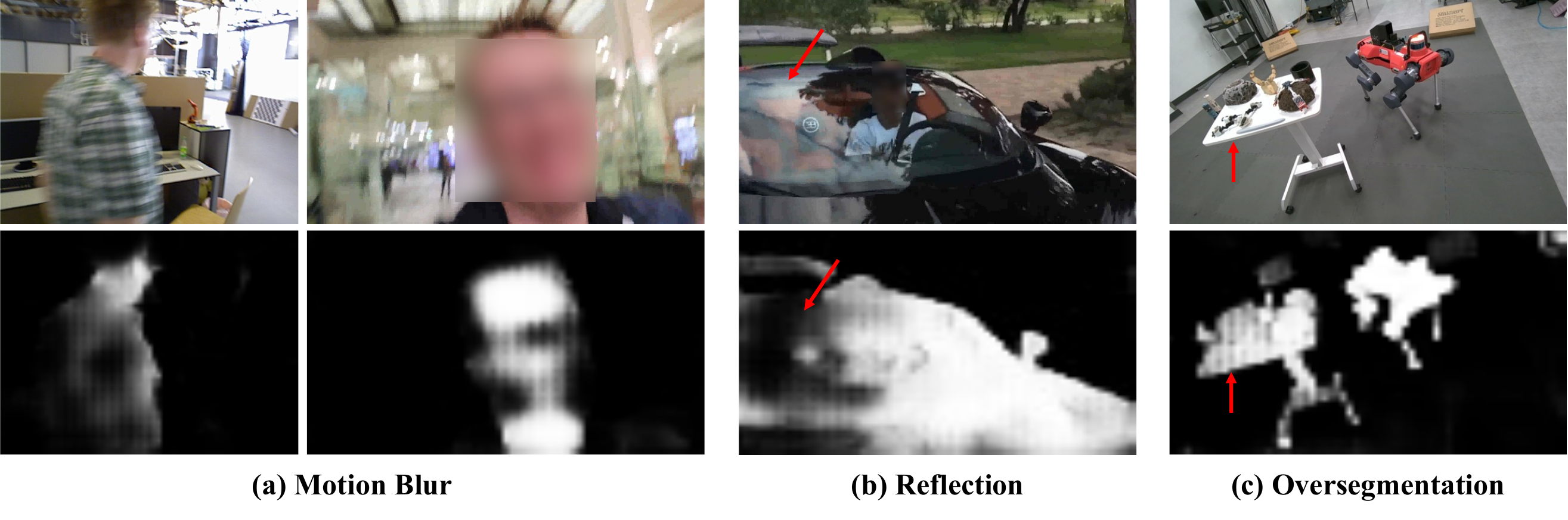}
\caption{\textbf{WildPose motion masks in challenging scenes.}
The examples show (a) moving regions left unmarked in blurred frames, (b) mask responses in reflective regions, and (c) a stationary table marked as dynamic.}
\label{fig:x_comparison_wildpose}
\vspace{-2mm}
\end{figure}

\begin{figure}[t]
\centering
\includegraphics[width=0.95\columnwidth]{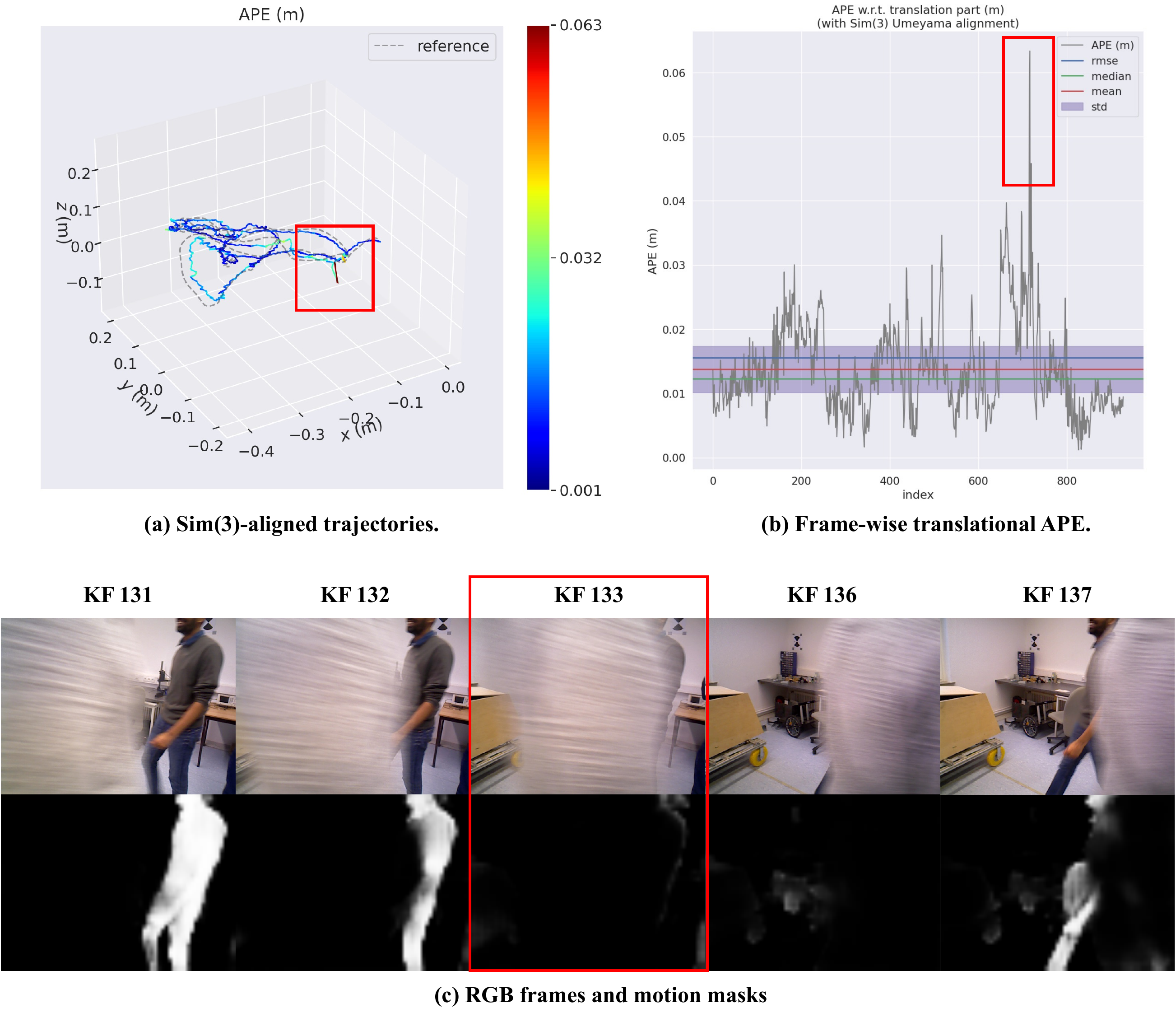}
\caption{\textbf{WildPose motion masks and tracking error on Bonn \texttt{Crowd}.}
(a) Sim(3)-aligned trajectories, with the reference shown as a dashed curve and the WildPose estimate colored by the translational component of Absolute Pose Error (APE).
(b) Frame-wise translational APE.
(c) RGB frames and WildPose motion masks around the highlighted event.
At Keyframe (KF) 133, the motion mask drops the blurred pedestrian, coinciding with a sharp APE spike and a local departure of the estimated trajectory.}
\label{fig:x_wildpose_crowd_errorcase}
\vspace{-2mm}
\end{figure}

\begin{figure*}[t]
\centering
\includegraphics[width=\textwidth]{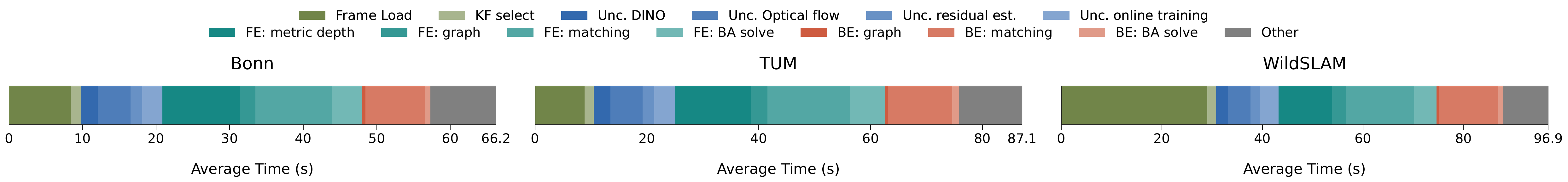}
\caption{\textbf{Component-wise runtime breakdown across the Bonn, TUM, and Wild-SLAM datasets.}
Each bar decomposes the average processing time into frame loading, keyframe selection, uncertainty estimation, Frontend (FE), Backend (BE), and other overhead.
}
\label{fig:x_runtime_breakdown}
\end{figure*}

We provide additional qualitative examples of uncertainty maps and motion masks under challenging motion and appearance conditions.
For the Bonn \texttt{Crowd} example, we also show the corresponding trajectory and frame-wise translational error.

\paragraph{DROID-W.}
DROID-W~\cite{Li_2026droidw} supervises uncertainty using DINO feature similarity at rigidly projected correspondences and uses the predicted uncertainty to rescale correspondence confidence in DBA.
\figref{fig:x_comparison_droidw}(a) shows a subject-following shot in which camera--subject co-motion keeps a walking pedestrian at a similar image location across nearby frames, and DROID-W assigns low uncertainty to the pedestrian.
Panel (b) shows low uncertainty on a slowly moving person, while panel (c) shows high uncertainty extending beyond the independently moving foreground.

\paragraph{WildPose.}
WildPose~\cite{zheng2026WildPose} predicts a motion mask for each newly created edge using a learned detector whose parameters remain fixed throughout the sequence.
\figref{fig:x_comparison_wildpose}(a) shows moving regions left unmarked in blurred frames, panel (b) shows mask responses in reflective regions, and panel (c) shows a stationary table marked as dynamic.

\paragraph{Motion Masks and Tracking Error.}
\figref{fig:x_wildpose_crowd_errorcase} shows WildPose masks alongside the Sim(3)-aligned trajectory and frame-wise translational Absolute Pose Error (APE) on Bonn \texttt{Crowd}.
Near Keyframe (KF) 133, the mask no longer covers the blurred pedestrian, coinciding with a local trajectory deviation and a peak in translational APE.
This example shows a temporal association between a change in motion-mask predictions and tracking error.

\section{Implementation Details}
\label{sec:supp_implementation}

\vspace{-1mm}
\paragraph{Feature and flow extraction.}
We extract FiT3D features with the \texttt{dinov2\_reg\_small\_fine} encoder.
Optical flow is estimated with MEMFOF~\cite{bargatin2025memfof} on symmetric raw-frame triplets using eight iterations.
For input images of size $H\times W$, our DROID-SLAM based tracker uses an $H/8\times W/8$ grid for dense correspondences and disparity~\cite{teed2021droidslam}.
We therefore bilinearly resize the estimated optical flow $\mathbf{f}_{ij}$ to this grid before rigid-flow fitting.
We scale the flow displacements and camera intrinsics by the corresponding width and height ratios so that estimated optical flow and rigid flow use the same tracking-grid coordinates.

\vspace{-1mm}
\paragraph{Temporal residual aggregation.}
The active temporal offsets are $\mathcal{K}=\{-2,+2\}$, and each offset has a separate robust camera-motion fit.
For the pair of frames $(i,i+k)$, we divide the pairwise flow residual from \eqnref{eq:flow_residual} by the signed temporal offset $k$ to normalize displacement per input video frame before averaging:
\begin{equation}
    \Delta\mathbf{f}_i(\bp)
    =\frac{1}{|\mathcal{K}|}
    \sum_{k\in\mathcal{K}}
    \frac{\Delta\mathbf{f}_{i,i+k}(\bp)}{k}.
    \label{eq:temporal_flow_residual}
\end{equation}
The magnitude $r_i$ from \eqnref{eq:flow_residual_magnitude} is measured in tracking-grid pixels per input video frame.
For raw residual thresholding, the reported thresholds $\tau=8,16$ input image pixels per frame correspond to $1,2$ tracking-grid pixels per frame, respectively.

\vspace{-1mm}
\paragraph{Camera-motion Jacobian.}
We provide the explicit image Jacobian $\mathbf{J}(\bp,d)$ used in \secref{sec:flow_cues}, where $d$ is disparity.
For pixel $\bp=(u,v)^{\mathsf{T}}$, let
$x=u-c_x$, $y=v-c_y$, and $Z=1/d$ denote its centered image coordinates and
current depth estimate. With intrinsics $(f_x,f_y,c_x,c_y)$ and camera twist
$\boldsymbol{\xi}=(t_x,t_y,t_z,\omega_x,\omega_y,\omega_z)^{\mathsf{T}}$,
we use the small-motion approximation to rigid flow $\hat{\mathbf f}=\mathbf{J}(\bp,d)\boldsymbol{\xi}$,
where $\mathbf{J}(\bp,d)$ is given by
{\small
\begin{equation}
\begin{pmatrix}
-f_xd & 0 & xd & \frac{xy}{f_y} & -f_x-\frac{x^2}{f_x} & \frac{f_x}{f_y}y \\[-1pt]
0 & -f_yd & yd & f_y+\frac{y^2}{f_y} & -\frac{xy}{f_x} & -\frac{f_y}{f_x}x
\end{pmatrix}.
\label{eq:flow_jacobian}
\end{equation}
}
This follows the standard camera-induced motion field used for flow decomposition~\cite{Wang_2026flow4dgsslam}.

\vspace{-1mm}
\paragraph{Robust flow fitting.}
For each temporal offset, we initialize the camera twist to zero and the IRLS weights to one, making the first update an ordinary least-squares fit.
At each subsequent iteration, we compute $s=1.4826\operatorname{median}(|e|)+10^{-6}$ from the horizontal and vertical scalar residuals $e$.
The IRLS weight is $w(e)=(1+e^2/(4s^2))^{-1}$.
The Cauchy scale is $2s$, and the fit uses at most 30 IRLS iterations.

\vspace{-1mm}
\paragraph{Online batch construction.}
A training sample contains the normalized residual map and visual feature map for one registered keyframe.
At each gradient step, the batch $\mathcal{B}$ contains at most 16 such keyframe samples.
We first select samples whose normalized residual maps have been computed but have not yet been used to update the predictor.
Remaining slots are filled by uniform random sampling from cached keyframes inside and outside the frontend sliding window, aiming for equal counts from the two groups.
Keyframes outside the window retain fixed normalized residual maps but remain in the training pool.
The selected samples contribute their pixel observations to $\mathcal{B}$, over which the losses in \eqnref{eq:uncer_res} and \eqnref{eq:uncer_prior} are averaged.

\vspace{-1mm}
\paragraph{Uncertainty optimization.}
We keep the FiT3D feature extractor fixed and optimize only the coefficients and bias of the affine predictor using gradient descent with a learning rate of $0.1$.
The coefficients use Kaiming normal initialization, and the bias is initialized to zero.
We apply weight decay of $0.002$ to the coefficients only.
Each new keyframe triggers at most 30 gradient steps.

\section{Runtime Analysis}
\label{sec:supp_runtime}

\paragraph{Component-wise breakdown.}
\figref{fig:x_runtime_breakdown} reports average total processing times per sequence of $66.2$\,s on Bonn, $87.1$\,s on TUM, and $96.9$\,s on Wild-SLAM.
The uncertainty-adaptation stages comprise FiT3D feature extraction, optical-flow computation, residual estimation, and online training, and together do not dominate total runtime.
TUM and Wild-SLAM spend more time on Frontend (FE) and Backend (BE) matching than Bonn.
Wild-SLAM also incurs additional frame-loading overhead because its $1280\times720$ input images are resized to $640\times360$ and corrected for lens distortion before tracking.

\section{Additional Uncertainty Comparisons}
\label{sec:supp_additional_uncertainty}

\begin{figure*}[t]
\centering
\includegraphics[width=0.80\textwidth]{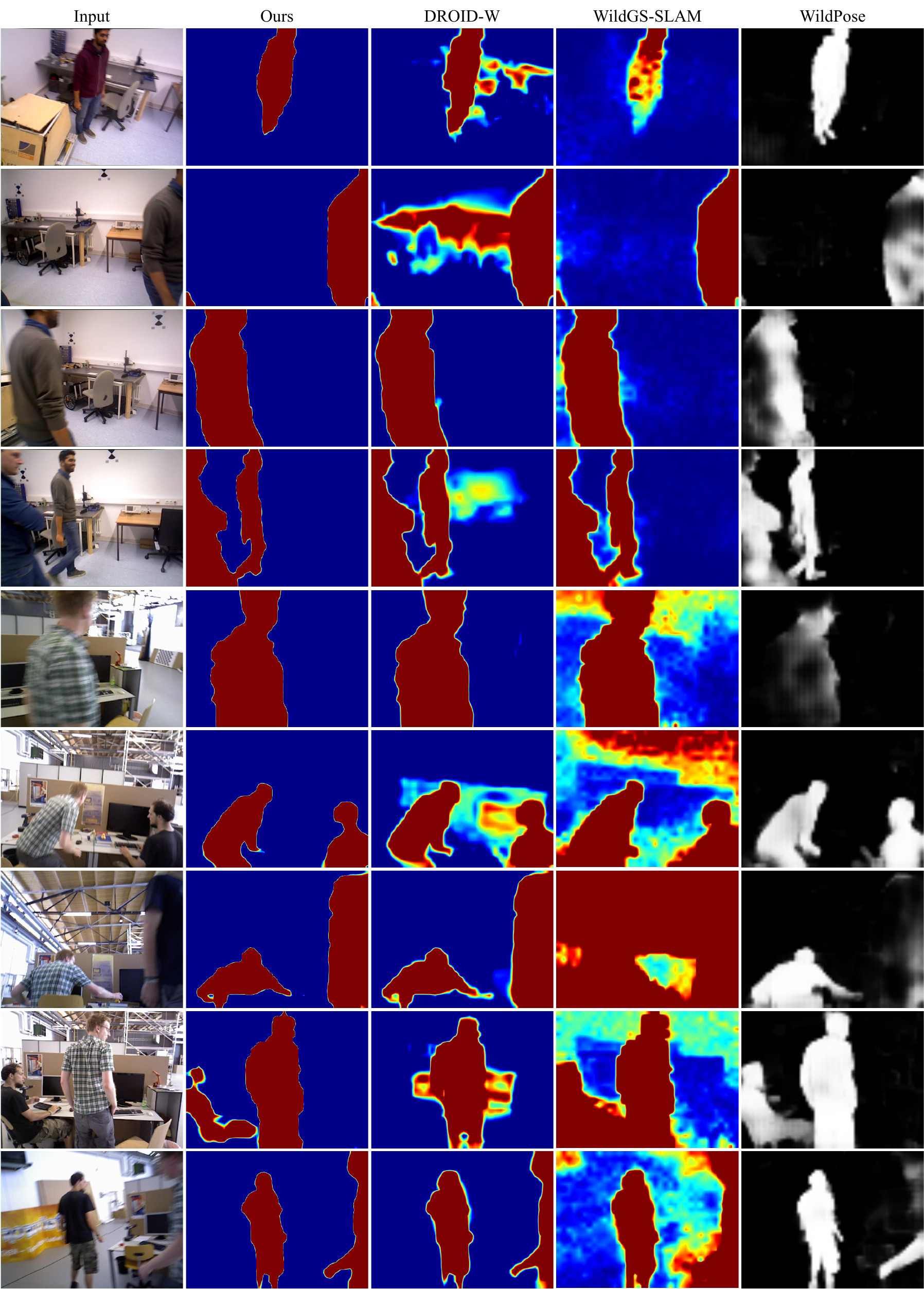}
\caption{\textbf{Additional comparisons of uncertainty maps and motion masks on Bonn and TUM.}
The examples include single- and multi-person motion under indoor dynamics and occlusion.}
\label{fig:additional_bonn_tum}
\end{figure*}

\begin{figure*}[t]
\centering
\includegraphics[width=\textwidth]{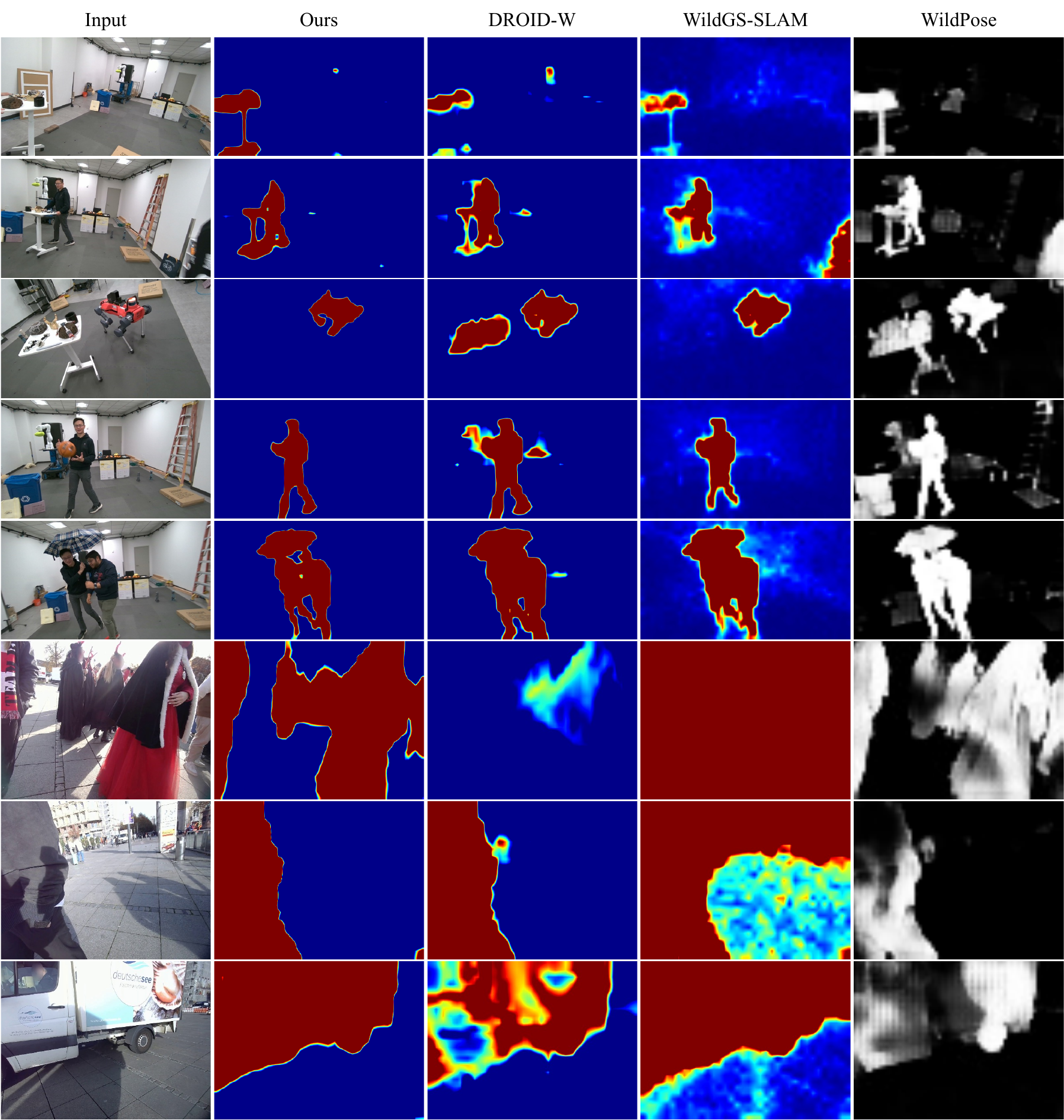}
\caption{\textbf{Additional comparisons of uncertainty maps and motion masks on Wild-SLAM and DROID-W scenes.}
The examples include moving people, robots, and other distractors in indoor and outdoor scenes.}
\label{fig:additional_wild_droidw}
\end{figure*}

\begin{figure*}[t]
\centering
\includegraphics[width=0.95\textwidth]{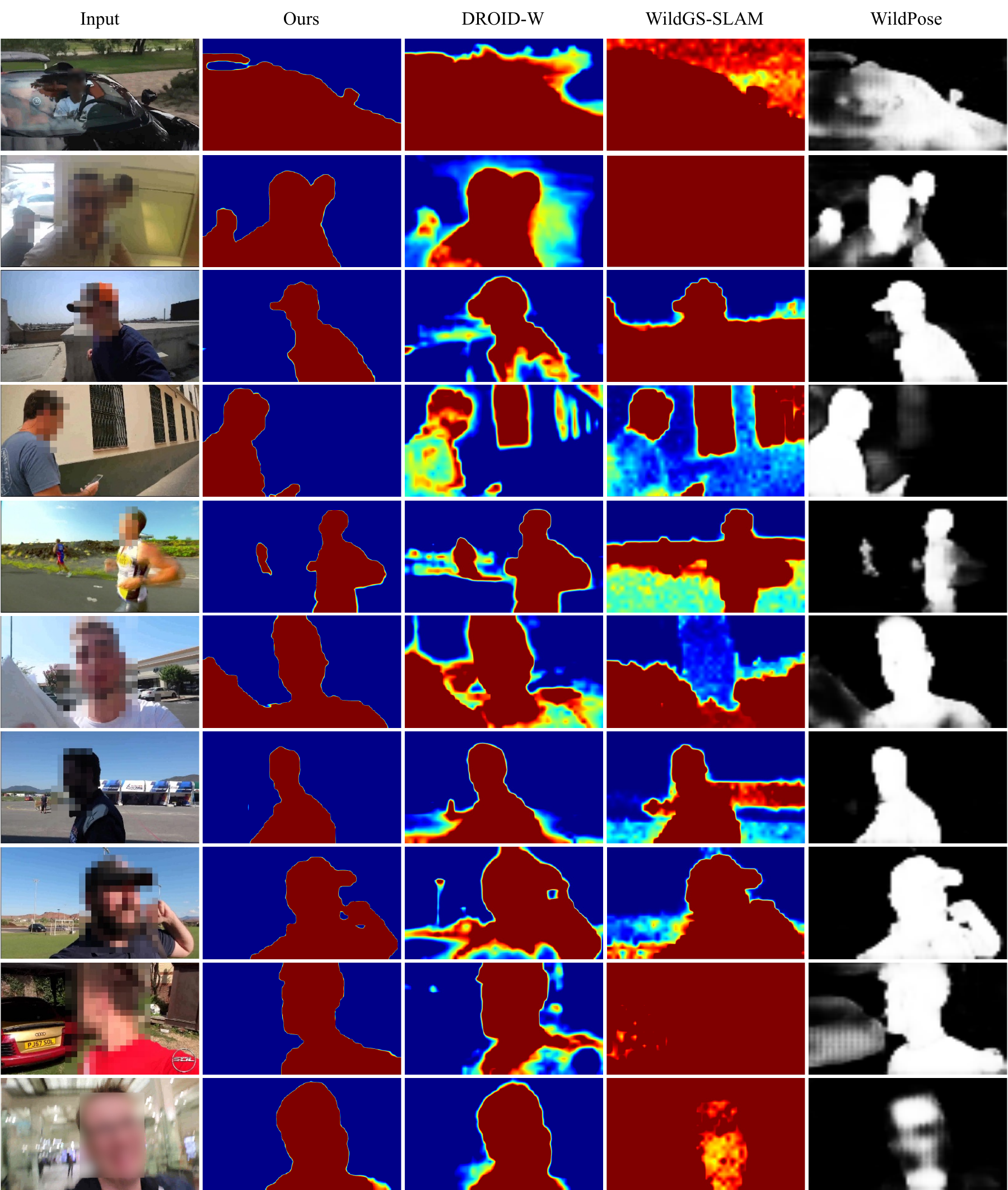}
\caption{\textbf{Additional comparisons of uncertainty maps and motion masks on unposed YouTube videos.}
The examples cover diverse outdoor motion and appearance conditions.}
\label{fig:additional_youtube}
\end{figure*}

Figures~\ref{fig:additional_bonn_tum}--\ref{fig:additional_youtube} provide additional qualitative comparisons of uncertainty maps and motion masks on Bonn, TUM, Wild-SLAM, DROID-W, and YouTube videos.
Each figure compares the uncertainty maps of \method{}, DROID-W, and WildGS-SLAM with the motion masks of WildPose.

\end{document}